\documentclass[lettersize,journal]{IEEEtran}
\usepackage{amsmath,amsfonts}
\usepackage{algorithmic}
\usepackage{algorithm}
\usepackage{array}
\usepackage[caption=false,font=normalsize,labelfont=sf,textfont=sf]{subfig}
\usepackage{textcomp}
\usepackage{stfloats}
\usepackage{url}
\usepackage{verbatim}
\usepackage{graphicx}
\usepackage{cite}
\usepackage{fvextra}
\usepackage{amsmath}
\usepackage{booktabs}
\usepackage{amssymb}
\usepackage{tabularx}
\usepackage{multirow}
\usepackage{makecell}
\usepackage{xcolor}
\usepackage[export]{adjustbox}
\usepackage{tikz}
\usepackage{pgfplots}
\pgfplotsset{compat=1.18}
\usepackage[colorlinks=true,citecolor=blue,linkcolor=blue,urlcolor=black]{hyperref}
\usepackage[nameinlink]{cleveref}
\AddToHook{env/thebibliography/begin}{\let\footnotesize\normalsize\linespread{0.95}\selectfont}
\crefname{figure}{Fig.}{Figs.}
\Crefname{figure}{Figure.}{Figures.}
\crefname{table}{Tab.}{Tabs.}
\Crefname{table}{Table.}{Tables.}

\begin{document}

% \title{A Simple Spiking Neural Network for Stereo Image Restoration}
\title{Material-Informed Agentic Framework for Unified STEM Image Restoration}

\author{Haoming Tong, Jin Xie, Ronghua Xu, Jing Nie, Yu Zhang ,Jiale Cao, and Yanwei Pang.
\thanks{Haoming Tong, Jin Xie and Ronghua Xu are with the School of Big Data and Software Engineering, Chongqing University, Chongqing 400044, China.}
    \thanks{
    Jing Nie is with the School of Microelectronics and Communication Engineering, Chongqing University, Chongqing 400044, China.}
    \thanks{
    Yu Zhang is with the School of Materials Science and Engineering,
    Chongqing University, Chongqing 400044, China.}
    \thanks{
    Jiale Cao and Yanwei Pang are with the School of Electrical and Information Engineering, Tianjin University, Tianjin 300072, China.}
}

\maketitle

\begin{abstract}

Atomic-resolution scanning transmission electron microscopy (STEM) images often suffer from coupled degradations, including electron counting fluctuations, detector anomalies, and scan distortions. STEM image restoration requires suppressing these degradations while preserving atomic-column positions and intensities. Although specialized restoration models can address different degradation types, their effects may overlap, and each restoration step changes the image state, making fixed tool execution sequences difficult to adapt to complex mixed-degradation conditions. To address this challenge, we propose STEM-AIR, an adaptive STEM image restoration framework that dynamically coordinates specialized tools through domain-specific degradation perception and execution feedback. Specifically, we construct a paired benchmark dataset covering seven degradation types and four practical mixed-degradation scenarios to train a library of scenario-specific restoration tools. We adapt a vision-language quality assessment model to assess restoration needs in STEM images through domain-specific instruction fine-tuning and incorporate no-reference metrics for complementary feedback. Guided by real-time observations and prior tool skills, STEM-AIR dynamically adjusts tool invocation sequences and termination decisions through rolling planning, candidate result selection, reflection, and rollback. 
Experiments show that STEM-AIR outperforms existing restoration methods on most evaluated metrics across four degradation scenarios and improves overall Top-1 accuracy in downstream crystal-structure template retrieval by 2.48\% compared with an existing STEM-to-structure pipeline.
\end{abstract}

% \begin{IEEEkeywords}
% Spiking neural network, Spike-driven, Stereo image restoration.
% \end{IEEEkeywords}

%%%%%%%%%
\begin{figure}[t]
	\centering
	\includegraphics[width=\columnwidth]{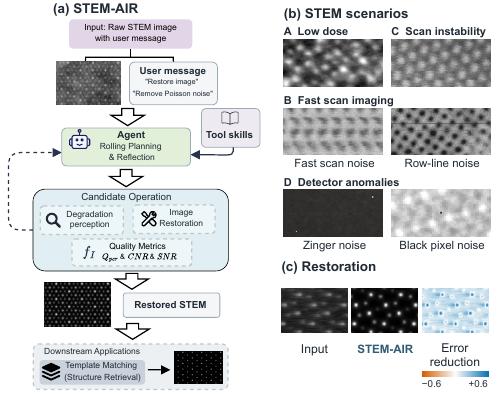}
	\caption{\textbf{Overview of STEM-AIR.}
		(a) Agentic STEM restoration guided by user requests, tool skills, and quality feedback.
		(b) Representative STEM degradation examples across four scenarios, adapted from~\cite{lobato2024deep, tong2026point}.
		(c) Restoration results and pixel-error reduction relative to simulated ground truth, where blue indicates reduced error, while orange indicates increased error.}
	\label{fig:STEM-AIR-intro}
\end{figure}
%%%%%%%%

\section{Introduction}
Scanning transmission electron microscopy (STEM) enables atomic-scale characterization of material structures, providing experimental evidence for atomic-column localization~\cite{lin2021temimagenet}, interface analysis~\cite{leitherer2023automatic}, and local lattice distortion measurements~\cite{luo2022high}, thereby facilitating the understanding of structure–property relationships~\cite{yankovich2015high}. However, electron counting fluctuations and detector noise reduce the image signal-to-noise ratio (SNR), while scan instabilities can introduce spatial distortions, hindering atomic-column localization and quantitative extraction of structural parameters~\cite{lobato2024deep}. In quantitative analysis, downstream tasks such as template matching and local structure recognition rely heavily on high-quality input images, as localization errors can lead to incorrect identification of crystal phases or orientations~\cite{ihara2022deep}. Therefore, improving STEM image quality is particularly important.

Compared with conventional natural image restoration, STEM image restoration faces degradations jointly introduced by electron detection and point-by-point scanning: Poisson counting noise and detector readout noise interfere with signal intensities, while fast scan noise, row-line noise, and scanning jitter distortion introduce directional or spatially correlated image distortions~\cite{braidy2012correcting, lobato2024deep}. To suppress these mixed degradations while preserving atomic-column positions and intensities, previous studies have mainly constructed synthetic paired datasets to train deep learning-based restoration networks~\cite{lin2021temimagenet}. Noise calibration on experimental STEM images and the simulation of diverse atomic structures have also been introduced to improve data realism for STEM image enhancement~\cite{li2025noise}. However, existing datasets primarily support the training of individual enhancement models, and their coverage and organization of complex degradation patterns remain limited. In practical imaging, a single network often struggles to balance the removal of different types of noise with the preservation of atomic-scale structural fidelity under complex degradation conditions~\cite{wang2020noise2atom, ihara2022deep, lobato2024deep,li2025noise}. Thus, beyond covering individual degradation types, benchmark restoration scenarios that systematically include diverse STEM degradations and their combinations are needed to provide a unified basis for training complex-degradation restoration models, evaluating their capabilities, and studying adaptive decision-making.

When addressing complex mixed degradations, conventional fixed strategies rely on a predefined order of restoration tools, whereas end-to-end all-in-one restoration networks learn a single feed-forward mapping for multiple degradations~\cite{2021swinir, airnet2022, 2022nafnet, 2022restormer, promptir2023}.With the development of vision-language models (VLMs) and large language models (LLMs), agent-based image restoration methods demonstrate superior performance over conventional feed-forward networks in complex degradation restoration~\cite{2024restoreagent, agenticir, 20254kagent, multiagent2026, 2026hybridagent}. This paradigm has also been extended to cross-task toolchains involving electron microscopy image enhancement, crystal structure reconstruction, and property prediction~\cite{choudhary2025microscopygpt, yang2026automat}. However, applying this paradigm to mixed-degradation STEM restoration requires accounting for degradation characteristics specific to electron microscopy. In STEM images, different degradation may coexist, while the effects of different restoration tools are not entirely independent~\cite{ihara2022deep, lobato2024deep}. Recognizing multiple degradations does not necessarily require invoking a corresponding tool for each one in sequence. Furthermore, each restoration step alters the frequency-domain characteristics and noise distribution of the image, thereby affecting the suitability of subsequent tools~\cite{agenticir, 2026hybridagent}. This requires the restoration process to dynamically adjust tool selection based on intermediate observations, while incorporating closed-loop decision-making capabilities to evaluate the benefit of each restoration step and autonomously determine when to terminate processing or roll back a result.

Motivated by the above observations, we propose STEM-AIR, a material-informed agentic framework for unified STEM image restoration. STEM-AIR uses domain-specific degradation observations to guide scenario-specific tool selection and couples the selection among candidate results with subsequent plan updates. To handle different degradation conditions, we draw on prior work on electron microscopy degradation modeling and construct a paired STEM dataset covering four representative scenarios: low-dose imaging, fast scanning, scan instability, and detector anomalies. These scenarios are designed by considering electron dose limitations, detector response, scan stability, and local signal anomalies~\cite{lobato2024deep}. Based on this dataset, we train specialized restoration tools targeting different degradation characteristics. To support quality perception during restoration, we perform STEM-specific instruction fine-tuning on DepictQA~\cite{2025depictqa} to diagnose residual degradations in the current image. We also introduce no-reference metrics, including image periodicity responses, signal-to-noise ratio (SNR), and contrast-to-noise ratio (CNR), to provide auxiliary quality feedback. Building on these components, STEM-AIR integrates prior tool skills with real-time quality feedback, unifying dynamic tool selection, candidate result selection, and termination decisions within a closed-loop decision-making process to achieve adaptive restoration of mixed degradations across different STEM imaging scenarios.

In summary, our main contributions are as follows:
\begin{itemize}
	\item We propose STEM-AIR, a closed-loop agentic framework that integrates tool skills, rolling planning, and reflection-based rollback to dynamically schedule restoration tools and termination decisions.
	
	\item We develop a domain-adapted vision-language quality evaluator via STEM instruction tuning, combining it with physical no-reference metrics to provide dual feedback for tool scheduling and candidate selection.
	
	\item We construct a paired STEM benchmark spanning seven degradations and four imaging scenarios, where STEM-AIR significantly surpasses state-of-the-art baselines and improves downstream Top-1 structural retrieval accuracy by 2.48\% compared with an existing STEM-to-structure pipeline.
\end{itemize}

%%%%%%%%%%%%%%%%%%%%%%%
%————————Related Work ——————————
%%%%%%%%%%%%%%%%%%%%%%%
\section{Related Work}

\subsection{STEM Image Simulation.}
STEM image restoration relies on training data with reliable reference targets, yet obtaining ground-truth images paired with degraded counterparts is difficult in practice. Existing studies primarily construct synthetic data through imaging simulation and degradation modeling. For instance, abTEM~\cite{madsen2020abtem} simulates the microscopy imaging process based on electron scattering calculations, but at a high computational cost. Conversely, TEMImageNet~\cite{lin2021temimagenet} adopts a simplified pipeline to efficiently generate annotated STEM data. To better align synthetic degradations with actual acquisition conditions, Lobato et al.~\cite{lobato2024deep} established physical degradation models incorporating detector and scan distortions. However, these studies mainly synthesize degraded samples based on isolated imaging mechanisms and noise distributions, without considering the coexistence of different degradations in practical imaging scenarios. In this work, we organize iDPC-STEM restoration scenarios covering diverse compound degradations, providing a unified dataset for training and evaluating restoration tools under different degradation conditions.

\subsection{STEM Image Restoration.}
Unlike natural image restoration~\cite{2021swinir, 2022nafnet, 2022restormer, airnet2022}, atomic-scale electron microscopy image restoration aims to suppress noise and imaging distortions while preserving atomic-column positions, intensities, and local structural information. Representative approaches include AtomSegNet~\cite{lin2021temimagenet} for joint denoising, deblurring, and localization, Noise2Atom~\cite{wang2020noise2atom} for unpaired denoising, Lobato et al.~\cite{lobato2024deep} for jointly correcting detector noise and scan distortions. Recent methods further exploit spatial-frequency characteristics: SFIN~\cite{li2025noise} and SCGN~\cite{li2026statistical} incorporate spatial-frequency information into electron microscopy image restoration. These methods primarily focus on developing individual
restoration models, whereas we investigate the adaptive coordination of heterogeneous tools for mixed-degradation STEM images based on degradation characteristics and intermediate restoration quality.

\subsection{Agents and Agentic Restoration.}
Driven by advances in LLMs~\cite{brown2020language, xu2026deepseek, qiu2026design} and MLLMs~\cite{li2023blip, liu2023visual, 2025depictqa}, coupling foundation models with domain-specific specialist models has emerged as an effective approach for low-level image restoration (IR). For multi-tool coordination, RestoreAgent~\cite{2024restoreagent} employs an MLLMs to jointly optimize degradation recognition, tool selection, and execution ordering, while MAIR~\cite{multiagent2026} incorporates degradation formation order as a planning prior to reduce search overhead. AgenticIR~\cite{agenticir} further integrates tool exploration experience with reflection and rollback to support dynamic replanning. In electron microscopy, AutoMat~\cite{yang2026automat} extends agentic workflows to the STEM-to-crystal reconstruction pipeline. However, these approaches primarily focus on natural images or downstream structural inference and are not specifically designed for mixed-degradation restoration of atomic-scale STEM images. How to construct domain-aware quality feedback to adaptively govern tool scheduling remains an open challenge. To address this challenge, we develop a closed-loop agentic framework for STEM image restoration that integrates domain-specific degradation recognition, no-reference quality metrics, and prior tool skills.

%%%%%%%%%%%%%%%%%%%%%%%
%————————Dataset Construction ——————————
%%%%%%%%%%%%%%%%%%%%%%%
\section{Dataset Construction}
\subsection{Clean Reference Image Generation}
We first generate clean iDPC-STEM reference images from two-dimensional crystal structures to support dataset construction for degradation perception and image restoration. iDPC-STEM is particularly suitable for imaging thin crystals containing light elements. Compared with conventional HAADF-STEM, it provides better visibility of light-element signals, facilitating the simultaneous observation of light and heavy atomic columns~\cite{yucelen2018phase, de2021imaging, shen2020atomic,lazic2016phase}. We collect 7,454 candidate 2D structures from JARVIS-DFT~\cite{choudhary2020joint} and 2DMatPedia~\cite{zhou20192dmatpedia}, following the CIF screening and structural preprocessing pipeline provided by the open-source implementation of AutoMat~\cite{yang2026automat}. The retained structures undergo in-plane supercell construction, unit-cell orthogonalization, and clustering based on projected structural patterns, yielding 1,695 CIF files for image simulation. The in-plane supercell repetition factors are $4\times4$, $8\times8$, $12\times12$, or $16\times16$.

We then use the open-source abTEM engine~\cite{madsen2020abtem} to simulate segmented-detector signals and reconstruct iDPC-STEM images at a sampling interval of $0.1~\text{\AA}/\text{pixel}$. To generate clean references, we bypass Poisson sampling of electron counts and directly use the expected detector signals while accounting for specimen scattering, probe response, detector geometry, and the iDPC reconstruction procedure, yielding 1,695 clean iDPC-STEM reference images. These images provide a common basis for subsequent degradation synthesis, supporting degradation-perception data construction and serving as clean supervision targets for paired image restoration.

\subsection{Degradation Modeling}
Following the electron microscopy degradation framework of Lobato et al.~\cite{lobato2024deep}, we consider seven degradation types: dose-dependent Poisson noise, Gaussian detector noise, fast scan noise, row-line noise, scanning jitter distortion, zinger noise, and black pixel noise.

To preserve the propagation characteristics of electron counting fluctuations during iDPC reconstruction, we apply Poisson sampling separately to the four detector channels in the abTEM simulation and reconstruct noisy images using the same pipeline as the clean references. We simulate six electron dose levels ranging from $1\times10^4$ to $6\times10^4~\mathrm{e}^{-}/\text{\AA}^{2}$. The remaining six types of degradation are synthesized using image-domain operators after reconstruction. For each degraded image, its corresponding clean reference is retained as the supervision target.

We define degradation-specific severity levels and perform stratified sampling across scenarios and degradation combinations to cover varying degradation intensities while maintaining balanced severity coverage in the test set. Detailed degradation formulations, parameter ranges, and sampling procedures are provided in the supplementary.

%%%%%%%%%
\begin{figure*}[t]
	\centering
	\includegraphics[width=\linewidth]{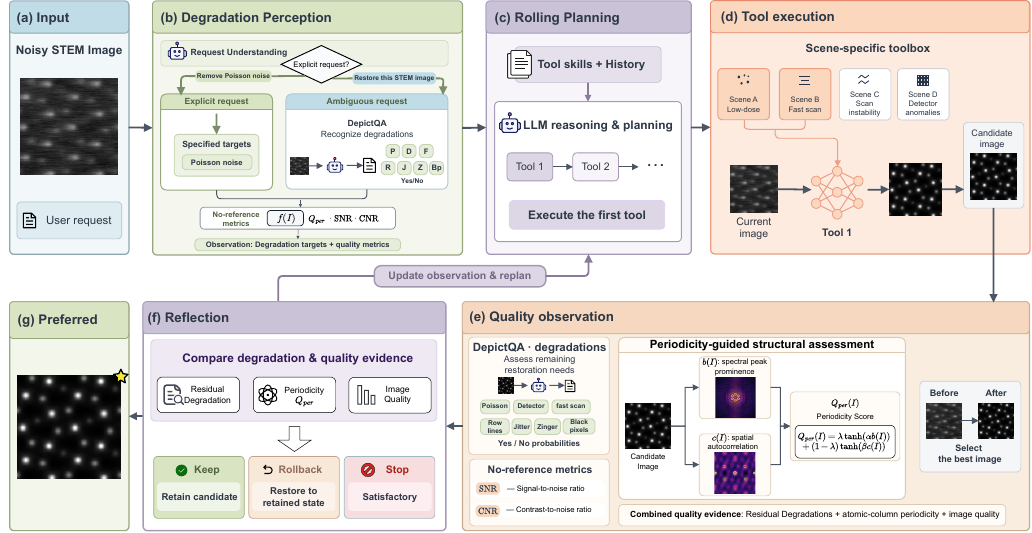}
	\caption{
		STEM-AIR workflow. The agent interprets user requests, identifies restoration targets, and iteratively executes restoration tools based on rolling planning. After each operation, reflection evaluates the candidate using degradation and no-reference quality observations, deciding whether to retain or roll back the result, replan, or terminate the process.
	}
	\label{fig:overall workflow}
\end{figure*}
%%%%%%%%

\subsection{Degradation Scene Construction}
STEM acquisition conditions introduce physical degradations with characteristic co-occurrence patterns~\cite{lobato2024deep}. We organize the degradation space into four scenarios based on electron-dose constraints, acquisition speed, scan stability, and detector reliability.

\begin{itemize}
	\item \textbf{Scene A: Low-dose imaging.} Electron counting fluctuations under limited electron doses are the primary degradation form, mainly manifesting as Poisson noise, potentially accompanied by Gaussian detector noise.
	
	\item \textbf{Scene B: Fast scan imaging.} The dominant degradations are fast scan noise and row-line noise, associated with detector-response effects and scan-line irregularities.
	
	\item \textbf{Scene C: Scan instability.} Scanning jitter distortion introduces spatially correlated displacements, resulting in structural distortions.
	
	\item \textbf{Scene D: Detector anomalies.} Localized signal anomalies take the form of zinger noise and black pixel noise.
\end{itemize}

Electron counting fluctuations and detector noise may coexist with scan distortions or localized anomalies. Therefore, we allow Poisson noise and Gaussian detector noise to coexist with the degradations in other scenarios.

%%%%%%%%%%%%%%%%%%%%%%%
%————————Method——————————
%%%%%%%%%%%%%%%%%%%%%%%
\section{Method}
\subsection{Workflow Design}
\noindent\textbf{Overall Workflow.}
Given a STEM image and user request, STEM-AIR uses an LLM to determine restoration targets and coordinate scenario-specific tools. Explicit requests directly specify the restoration targets, whereas ambiguous requests rely on STEM-specific degradation recognition and no-reference quality observations to determine restoration needs. The agent then iteratively executes selected tools and evaluates each candidate from three complementary aspects: residual degradations, atomic-column periodicity, and general image quality. Based on these observations, the reflection mechanism determines whether to retain the candidate, roll back to the previously retained state, or terminate restoration. The remaining restoration plan is subsequently updated according to the latest retained image and execution history.

\noindent\textbf{Periodicity-Guided Reflection and Rollback.}
A restoration operation may fail to sufficiently alleviate the target degradation or may disrupt the periodic features of atomic-column arrangements even when the target degradation is reduced. Therefore, we introduce a periodicity score that combines spectral peak prominence and spatial autocorrelation to provide structural quality feedback during restoration:
\begin{equation}
	Q_{\mathrm{per}}(I) =\lambda \tanh\!\bigl(\alpha b(I)\bigr) +(1-\lambda)\tanh\!\bigl(\beta c(I)\bigr)
	\label{eq:periodicity}
\end{equation}
where $b(I)$ measures the normalized prominence of spectral peaks relative to their local backgrounds in the Fourier domain, while $c(I)$ measures the maximum off-center autocorrelation response relative to the central response in the spatial domain. These two components provide complementary evidence of atomic-column periodicity. The parameter $\lambda$ controls their relative contributions, while $\alpha$ and $\beta$ adjust their respective saturation rates under the $\tanh$ mapping.

Inspired by the human reasoning process in image restoration, we incorporate a reflection mechanism to evaluate candidate results after each tool invocation. As illustrated in~\cref{fig:overall workflow}, the agent compares the candidate with the previously retained image using three complementary sources of evidence: residual degradation predictions from DepictQA~\cite{2025depictqa}, atomic-column periodicity measured by $Q_{\mathrm{per}}$, and general no-reference image quality metrics. If the target degradation is alleviated without unacceptable structural or quality loss, the candidate is retained as the new restoration state. Otherwise, the agent rolls back to the previous image state. When the restoration is considered satisfactory, the agent terminates the process. The execution history and assessment feedback are preserved to guide subsequent replanning.

\noindent\textbf{Rolling Planning Mechanism.}
When multiple degradations coexist in an image, their interactions may affect the effectiveness of restoration tools, while each operation can alter the image conditions encountered by subsequent tools. Building on the reflection mechanism, STEM-AIR adopts a rolling planning strategy that reassesses restoration needs based on the latest observations of the retained image and the history of previous attempts, updating subsequent tool selection and execution order accordingly.

Specifically, STEM-AIR combines user-specified restoration targets or degradation perception results with current quality observations to determine the restoration needs. It then maps these needs to the corresponding scenario categories, selects appropriate tools, and generates an ordered restoration plan. At each iteration, the system executes only the first operation in the plan, evaluates the candidate result, and performs reflection. If further restoration is required, STEM-AIR replans based on the latest state of the retained image, reassessing the remaining restoration needs, tool applicability, and execution order. In this way, the initial plan provides a starting direction for restoration, while subsequent operations are progressively updated according to the actual restoration progress.

\subsection{STEM Image Degradation Perception}
\noindent\textbf{Recognizing Degradations.}
STEM image restoration requires recognizing which degradations need to be addressed and determining whether they have been sufficiently alleviated after applying restoration tools. Current general-purpose image quality assessment models are not tailored to STEM-specific degradation types and typically provide overall quality scores rather than degradation-specific diagnoses, limiting their applicability to adaptive STEM restoration.

To address these challenges, we adopt DepictQA~\cite{2025depictqa}, a multimodal image quality evaluation model that analyzes image quality through visual understanding and language-based interaction, as the foundation of our perception module. However, its original degradation coverage is insufficient for STEM images. Therefore, we adapt DepictQA to the STEM domain using an instruction-tuning dataset and LoRA~\cite{hu2021lora} fine-tuning. In addition, we use its response confidence to quantify the model's preference for different answers, providing the agent with auxiliary cues to recognize restoration needs that may be overlooked by its predictions. Detailed fine-tuning configurations and degradation recognition results are provided in the supplementary material.

\noindent\textbf{No-Reference Quality Assessment.}
However, VLMs may produce inaccurate degradation assessments. To complement VLM-based observations, we incorporate no-reference metrics to characterize image intensity and contrast. Specifically, the periodicity score defined in Eq.~\eqref{eq:periodicity} characterizes the preservation of atomic-column periodicity, while SNR and CNR characterize signal variations and the separability between bright foreground and background regions. These metrics provide complementary quantitative cues for assessing image quality without reference images.

\subsection{Restoration Tools}
\noindent\textbf{Restoration Tool Selection.}
In building the restoration tool library, we construct a heterogeneous restoration toolbox combining general-purpose architectures and STEM-specific models. Specifically, MambaIR~\cite{guo2024mambair}, Restormer~\cite{2022restormer}, and NAFNet~\cite{2022nafnet} provide complementary state-space, Transformer, and convolutional modeling capabilities, while SFIN~\cite{li2025noise} and SCGN~\cite{li2026statistical} incorporate spatial-frequency priors tailored to electron microscopy images. We retain the original backbone design of each model, adapt its inputs and outputs to single-channel STEM images, and further adapt the models to our in-house STEM dataset, providing candidate tools for the restoration operations planned by the agent.

\noindent\textbf{Restoration Tool Skill.}
Restoration models exhibit different levels of applicability across scenarios and degradation combinations. Although the toolbox provides multiple restoration options, selecting an appropriate tool for the current image requires knowledge of each model's applicable conditions and its potential effects on image quality. To provide the large language model with such knowledge, we organize empirical tool-use experience into a Restoration Tool Skill. The skill summarizes scenario-specific tool applicability and selection recommendations. Details on the construction of the Restoration Tool Skill are provided in the supplementary. During planning, the agent combines experience-based priors with current restoration objectives and quality observations to prioritize candidate tools.

\begin{table*}[t]
	\centering
	\caption{Restoration quality and atomic-structure fidelity across four STEM scenes. Best results are \textbf{bold}; second-best are \underline{underlined}.}
	\label{tab:main_results}
	
	\scriptsize
	\renewcommand{\arraystretch}{1.08}
	
	% ================ (a) Restoration Quality ================
	\begin{minipage}[t]{0.489\textwidth}
		\vspace{0pt}
		\centering
		\textbf{(a) Restoration Quality}
		
		\vspace{3pt}
		\setlength{\tabcolsep}{2pt}
		
		\resizebox{\linewidth}{!}{%
			\begin{tabular}{@{}l*{10}{c}@{}}
				\toprule
				Method &
				\multicolumn{2}{c}{A} &
				\multicolumn{2}{c}{B} &
				\multicolumn{2}{c}{C} &
				\multicolumn{2}{c}{D} &
				\multicolumn{2}{c}{Overall} \\
				\cmidrule(lr){2-3}
				\cmidrule(lr){4-5}
				\cmidrule(lr){6-7}
				\cmidrule(lr){8-9}
				\cmidrule(lr){10-11}
				& PSNR & SSIM
				& PSNR & SSIM
				& PSNR & SSIM
				& PSNR & SSIM
				& PSNR & SSIM \\
				\midrule
				FCN\cite{lee2020deep}
				& 36.74 & 0.9706 & 31.75 & \underline{0.9344}
				& 29.76 & 0.9357 & 33.29 & 0.9383
				& 32.89 & 0.9448 \\
				
				AtomSegNet\cite{lin2021temimagenet}
				& 33.09 & 0.9272 & 28.68 & 0.9013
				& 28.14 & 0.9012 & 33.44 & 0.9399
				& 30.84 & 0.9174 \\
				
				MoE-DIVAESR\cite{yang2026automat}
				& 33.10 & 0.9304 & 24.12 & 0.7743
				& 26.18 & 0.8672 & 29.57 & 0.8747
				& 28.24 & 0.8617 \\
				
				SFIN\cite{li2025noise}
				& \textbf{44.22} & \textbf{0.9908}
				& \underline{34.31} & 0.9289
				& \underline{33.63} & \underline{0.9638}
				& \underline{40.19} & 0.9652
				& \underline{38.09} & \underline{0.9622} \\
				
				SCGN\cite{li2026statistical}
				& 42.93 & \underline{0.9875}
				& 32.66 & 0.9297
				& 31.97 & 0.9550
				& 39.22 & \underline{0.9755}
				& 36.70 & 0.9619 \\
				
				STEM-AIR(Ours)
				& \underline{43.71} & 0.9824
				& \textbf{38.60} & \textbf{0.9550}
				& \textbf{36.45} & \textbf{0.9739}
				& \textbf{42.83} & \textbf{0.9811}
				& \textbf{40.40} & \textbf{0.9731} \\
				\bottomrule
			\end{tabular}%
		}
	\end{minipage}
	\hfill
	% ================ (b) Atomic Structure Fidelity ================
	\begin{minipage}[t]{0.49\textwidth}
		\vspace{0pt}
		\centering
		\textbf{(b) Atomic Structure Fidelity}
		
		\vspace{3pt}
		\setlength{\tabcolsep}{1.5pt}
		
		\resizebox{\linewidth}{!}{%
			\begin{tabular}{@{}l*{12}{c}@{}}
				\toprule
				Method & \multicolumn{3}{c}{A} & \multicolumn{3}{c}{B}
				& \multicolumn{3}{c}{C} & \multicolumn{3}{c}{D} \\
				\cmidrule(lr){2-4}\cmidrule(lr){5-7}
				\cmidrule(lr){8-10}\cmidrule(lr){11-13}
				& F1 & Loc. & NN & F1 & Loc. & NN
				& F1 & Loc. & NN & F1 & Loc. & NN \\
				\midrule
				FCN\cite{lee2020deep}
				& 0.984 & 0.268 & 1.372
				& 0.946 & 0.431 & 1.793
				& 0.942 & 0.593 & 2.202
				& 0.951 & 0.340 & 1.718 \\
				
				AtomSegNet\cite{lin2021temimagenet}
				& 0.943 & 0.338 & 1.776
				& 0.955 & 0.531 & 1.678
				& 0.898 & 0.715 & 2.891
				& 0.960 & 0.321 & 1.636 \\
				
				MoE-DIVAESR\cite{yang2026automat}
				& 0.943 & 0.349 & 1.783
				& 0.795 & 0.780 & 2.077
				& 0.857 & 0.782 & 3.298
				& 0.873 & 0.412 & 2.061 \\
				
				SFIN\cite{li2025noise}
				& \textbf{0.998} & \textbf{0.090} & \textbf{0.427}
				& \underline{0.959} & \underline{0.350} & 0.837
				& \underline{0.975} & \underline{0.419} & \underline{1.382}
				& 0.976 & \underline{0.147} & \underline{0.721} \\
				
				SCGN\cite{li2026statistical}
				& \underline{0.997} & \underline{0.096} & \underline{0.461}
				& \textbf{0.971} & 0.404 & \underline{0.832}
				& 0.969 & 0.473 & 1.626
				& \underline{0.978} & 0.168 & 0.811 \\
				
				STEM-AIR(Ours)
				& 0.992 & 0.102 & 0.475
				& 0.951 & \textbf{0.248} & \textbf{0.784}
				& \textbf{0.982} & \textbf{0.320} & \textbf{0.910}
				& \textbf{0.987} & \textbf{0.122} & \textbf{0.543} \\
				\bottomrule
			\end{tabular}%
		}
	\end{minipage}
\end{table*}

%%%%%%%%%%%%%%%%%%%%%%%
%————————Experiments——————————
%%%%%%%%%%%%%%%%%%%%%%%
\section{Experiments}
\subsection{Experimental Setup}
\label{sec:experiments}
\noindent\textbf{Structure Details for STEM-AIR.}
To recognize degradations in STEM images, STEM-AIR uses a DepictQA~\cite{2025depictqa} model fine-tuned on STEM images for degradation perception and post-restoration assessment. For restoration planning and reflection, we adopt DeepSeek v4.1-flash~\cite{xu2026deepseek} with a sampling temperature of 0. Additional robustness evaluations with different LLM backbones are provided in the supplementary.

\noindent\textbf{Training of Restoration Tools.} 
We split the 1,695 clean references into training, validation, and test sets at an 8:1:1 ratio. For each clean reference, four degraded variants are generated under each of the four scenarios, yielding 27,120 paired samples in total. Each restoration method is trained independently for each scene, resulting in four scene-specific models per method. Detailed data statistics and training configurations are provided in the supplementary.

\noindent\textbf{Comparison Methods and Evaluation Metrics.}
We compare STEM-AIR with FCN~\cite{lee2020deep}, AtomSegNet~\cite{lin2021temimagenet}, and MoE-DIVAESR~\cite{yang2026automat}, as well as the domain-specific restoration methods SFIN~\cite{li2025noise} and SCGN~\cite{li2026statistical} included in our toolbox. Peak Signal-to-Noise Ratio (PSNR) and Structural Similarity Index Measure (SSIM)~\cite{wang2004imagepsnr} are used to evaluate restoration quality, while reference-peak detection F1 (F1), localization error (Loc., px), and nearest-neighbor spacing error (NN, \%)~\cite{eliasson2024localization, manzorro2022exploring, lee2020deep,nord2017atomap} assess atomic-structure fidelity. We report the total number of restoration tool calls (Calls) to evaluate agent execution efficiency. For downstream template matching, Top-1 and Top-3 retrieval accuracies are used to assess structure retrieval performance. Metric details are provided in the Supplementary.

\subsection{Comparisons with Other Methods}
\noindent\textbf{Evaluation on the Synthetic Dataset.} 
We evaluate the baseline methods on our synthetic STEM dataset. For a fair comparison, all trainable baselines are retrained using our training split. SFIN and SCGN are additionally evaluated as standalone restoration methods, rather than only as components of the STEM-AIR tool library. 

As shown in~\cref{tab:main_results}, STEM-AIR achieves better restoration performance than the baseline methods on most metrics across diverse degradation scenes.

\begin{figure}[t]
	\centering
	\includegraphics[width=\columnwidth]{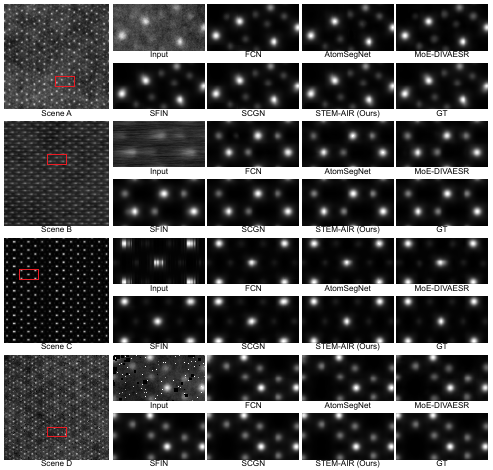}
	\caption{
		Qualitative restoration results across four synthetic STEM degradation scenes. Comparison methods are FCN~\cite{lee2020deep}, AtomSegNet~\cite{lin2021temimagenet}, MoE-DIVAESR~\cite{yang2026automat}, SFIN~\cite{li2025noise} and SCGN~\cite{li2026statistical}.
	}
	\label{fig:scenes_ABCD}
\end{figure}

\Cref{fig:scenes_ABCD} presents qualitative comparisons of restoration results across the four scenarios. In Scene A, AtomSegNet~\cite{lin2021temimagenet} and MoE-DIVAESR~\cite{yang2026automat} incorrectly estimate the intensities of weak atomic columns in the upper-right region, resulting in uneven enhancement or attenuation. In contrast, our method better preserves the relative intensities. Under fast-scan imaging (Scene B), the baseline methods excessively suppress a weak atomic column, while our method removes fast scan noise and better preserves its intensity. For scan instability (Scene C), the atomic columns restored by the baseline methods exhibit varying degrees of horizontal broadening, whereas our method better recovers their widths and profiles. Finally, in the detector-anomaly case (Scene D), the baseline methods attenuate the intensities of some genuine bright atomic columns. Our method suppresses zinger noise and black pixel noise while preserving the local contrast between bright and weak columns.

\begin{figure*}[t]
	\centering
	\includegraphics[width=\textwidth]{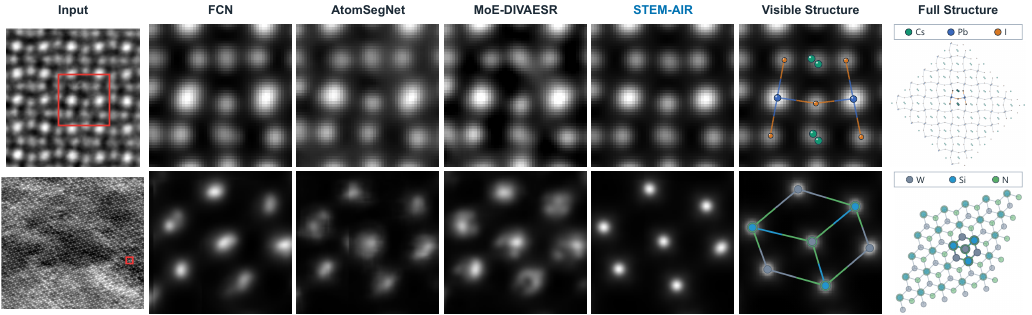}\par
	\caption{Qualitative comparison of different restoration methods on real iDPC-STEM images. All methods are trained on our synthetic dataset. Comparison methods are FCN~\cite{lee2020deep}, AtomSegNet~\cite{lin2021temimagenet} and MoE-DIVAESR~\cite{yang2026automat}.}
	\label{fig:real-stem}
\end{figure*}

\noindent\textbf{Evaluation on Real Data.} 
To further evaluate the restoration capability of STEM-AIR under practical imaging conditions, we select two sets of experimental iDPC-STEM images from published studies for qualitative evaluation~\cite{ma2023situ, tong2026point}. \Cref{fig:real-stem} presents the restoration results. STEM-AIR more effectively suppresses background interference, produces clearer atomic-column contours, and preserves the main periodic arrangement of atomic columns.

\subsection{Effectiveness of STEM-AIR}
In this section, we conduct ablation experiments to examine the contributions of STEM-specific degradation perception, rolling planning, Restoration Tool Skill, and periodicity-based quality feedback. We further compare STEM-AIR with a fixed two-step strategy determined on the validation set to assess the benefit of adaptive tool selection.

%%%%%%%%%%
\begin{table}[t]
  \centering
  \caption{w/o FT: pretrained DepictQA; w/ FT: DepictQA fine-tuned on our data. Calls denotes the number of restoration tool calls per scene. Best results are in \textbf{bold}.}
  \label{tab:ab_depictqa}
  %\small
  %\setlength{\tabcolsep}{2pt}
  \renewcommand{\arraystretch}{1.08}
  \resizebox{\columnwidth}{!}{%
  \begin{tabular}{l ccc ccc}
    \toprule
    \multirow{2}{*}{Scene} & \multicolumn{3}{c}{w/ FT} & \multicolumn{3}{c}{w/o FT} \\
    \cmidrule(lr){2-4} \cmidrule(lr){5-7}
     & PSNR $\uparrow$ & SSIM $\uparrow$ & Calls $\downarrow$ & PSNR $\uparrow$ & SSIM $\uparrow$ & Calls $\downarrow$ \\
    \midrule
    A & \textbf{43.71} & \textbf{0.9824} & \textbf{917}   & 38.65          & 0.9751          & 3,787 \\
    B & 38.60          & 0.9550          & \textbf{1,237} & \textbf{39.56} & \textbf{0.9721} & 4,108 \\
    C & \textbf{36.45} & \textbf{0.9739} & \textbf{1,118} & 30.71          & 0.9429          & 4,230 \\
    D & \textbf{42.83} & \textbf{0.9811} & \textbf{965}   & 33.77          & 0.9378          & 3,971 \\
    \bottomrule
  \end{tabular}%
  }
\end{table}
%%%%%%%%%%
\subsubsection{Effectiveness of STEM-Specific DepictQA}
To evaluate the effectiveness of STEM-domain fine-tuning of DepictQA~\cite{2025depictqa} for image restoration, we compare two inference settings of STEM-AIR: (a) using the fine-tuned DepictQA and (b) using the original DepictQA. We use identical restoration requests and tool-call budgets across all four test scenarios. As shown in~\cref{tab:ab_depictqa}, the full STEM-AIR achieves higher PSNR and SSIM in Scenes A, C, and D. The Full setting requires fewer tool calls in all four scenarios, with 4,237 calls in total, accounting for only 26.3\% of those made by the Original setting. In Scene B, although the original DepictQA achieves higher PSNR and SSIM, it requires 4,108 tool calls, approximately 3.3 times as many as the Full setting. Overall, STEM-AIR with STEM-fine-tuned DepictQA achieves better restoration quality with fewer restoration tool calls.

\subsubsection{Effectiveness of the Periodicity Score}
To evaluate the contribution of the periodicity score, we remove this metric while keeping all other components unchanged. As shown in~\cref{tab:ablation_periodicity}, the full STEM-AIR achieves higher PSNR in Scenes B, C, and D. Since pixel-level metrics may not fully reflect the preservation of atomic structures, we further evaluate atomic-column peak detection and localization accuracy. The results show that the full model performs better across Scenes B--D. This suggests that periodicity-based
feedback provides additional structural guidance, although its effectiveness varies across scene.
%%%%%%%%%%
\begin{table}[t]
	\centering
	\small
	\setlength{\tabcolsep}{4pt}
	\caption{Ablation on the periodicity score (P.S.) across four scenes.}
	\label{tab:ablation_periodicity}
	\begin{tabular}{llccccc}
		\toprule
		Scene & Method & PSNR$\uparrow$ & SSIM$\uparrow$ & F1$\uparrow$ & Loc.$\downarrow$ & NN$\downarrow$ \\
		\midrule
		\multirow{2}{*}{A}
		& w/ P.S.  & 43.71 & 0.9824 & 0.9920 & 0.1019 & 0.4747 \\
		& w/o P.S. & \textbf{44.05} & \textbf{0.9908} & \textbf{0.9977} & \textbf{0.0944} & \textbf{0.4293} \\
		\midrule
		\multirow{2}{*}{B}
		& w/ P.S.  & \textbf{38.60} & \textbf{0.9550} & \textbf{0.9508} & \textbf{0.2481} & 0.7837 \\
		& w/o P.S. & 38.53 & 0.9512 & 0.9437 & 0.2505 & \textbf{0.7833} \\
		\midrule
		\multirow{2}{*}{C}
		& w/ P.S.  & \textbf{36.45} & \textbf{0.9739} & \textbf{0.9819} & \textbf{0.3195} & \textbf{0.9103} \\
		& w/o P.S. & 36.13 & 0.9721 & 0.9800 & 0.3342 & 0.9581 \\
		\midrule
		\multirow{2}{*}{D}
		& w/ P.S.  & \textbf{42.83} & \textbf{0.9811} & \textbf{0.9868} & \textbf{0.1216} & \textbf{0.5431} \\
		& w/o P.S. & 42.33 & 0.9757 & 0.9813 & 0.1339 & 0.5962 \\
		\bottomrule
	\end{tabular}
\end{table}
%%%%%%%%%%

\subsubsection{Effectiveness of Rolling Planning}

To evaluate the effectiveness of rolling planning, we compare two inference settings:
(a) the full STEM-AIR framework and
(b) a variant without rolling planning (\textit{w/o Rolling Planning}).
In the latter setting, the agent follows a fixed restoration sequence generated at the beginning of the process, and intermediate reflection results are not used to update the remaining plan.

As shown in~\cref{tab:ablation_rolling_planning}, the full STEM-AIR achieves higher restoration quality, while disabling rolling planning leads to performance degradation in most evaluation metrics. Additional qualitative comparisons in the supplementary further illustrate how rolling planning enables the agent to adapt its restoration strategy based on intermediate feedback.

%%%%%%%%%%
\begin{table}[t]
  \centering
  \caption{Ablation study on rolling planning: restoration quality across four STEM scenes. Best results are in \textbf{bold}.}
  \label{tab:ablation_rolling_planning}
  \small
  \setlength{\tabcolsep}{3pt}
  \renewcommand{\arraystretch}{1.1}
  \begin{tabular}{lcccc}
    \toprule
    \multirow{2}{*}{Scene} & \multicolumn{2}{c}{w/ Rolling Planning} & \multicolumn{2}{c}{w/o Rolling Planning} \\
    \cmidrule(lr){2-3} \cmidrule(lr){4-5}
     & PSNR $\uparrow$ & SSIM $\uparrow$ & PSNR $\uparrow$ & SSIM $\uparrow$ \\
    \midrule
    A & 43.71 & 0.9824 & \textbf{43.81} & \textbf{0.9892} \\
    B & \textbf{38.60} & \textbf{0.9550} & 29.40 & 0.8018 \\
    C & \textbf{36.45} & \textbf{0.9739} & 32.08 & 0.9379 \\
    D & \textbf{42.83} & \textbf{0.9811} & 32.99 & 0.9184 \\
    \bottomrule
  \end{tabular}
\end{table}
%%%%%%%%%%

\subsubsection{Effectiveness of Restoration Tool Skill}
To evaluate the contribution of Restoration Tool Skill, we compare the full STEM-AIR with a variant that removes skill-based experience guidance. In this setting, the agent selects restoration tools based on the current image state and feedback accumulated during the ongoing restoration process. We assess how the experience-based prior provided by the Restoration Tool Skill influences restoration decisions and trial-and-error efficiency.As shown in~\cref{tab:ablation_skill}, removing Restoration Tool Skill leads to lower restoration quality across most scenes and increases the average number of tool calls. These results suggest that the prior tool-use skill helps guide tool selection under mixed degradations, reducing unnecessary trial and error and improving restoration efficiency.
%%%%%%%%%%
\begin{table}[t]
  \centering
  \caption{Ablation study on the Restoration Tool Skill across four STEM scenes. Best performances are in \textbf{bold}.}
  \label{tab:ablation_skill}
  \setlength{\tabcolsep}{3pt}
  \resizebox{0.92\columnwidth}{!}{%
    \begin{tabular}{@{}lcccccc@{}}
      \toprule
      \multirow{2}{*}{Scene}
        & \multicolumn{3}{c}{\shortstack{w/ Restoration\\Tool Skill}}
        & \multicolumn{3}{c}{\shortstack{w/o Restoration\\Tool Skill}} \\
      \cmidrule(lr){2-4} \cmidrule(lr){5-7}
        & PSNR $\uparrow$ & SSIM $\uparrow$ & Calls $\downarrow$
        & PSNR $\uparrow$ & SSIM $\uparrow$ & Calls $\downarrow$ \\
      \midrule
      A & \textbf{43.71} & 0.9824          & 917             & 42.85 & \textbf{0.9859} & \textbf{913} \\
      B & \textbf{38.60} & \textbf{0.9550} & \textbf{1{,}237} & 23.99 & 0.7041          & 2{,}752 \\
      C & \textbf{36.45} & \textbf{0.9739} & \textbf{1{,}118} & 32.50 & 0.9491          & 1{,}325 \\
      D & \textbf{42.83} & \textbf{0.9811} & \textbf{965}     & 35.27 & 0.9439          & 1{,}226 \\
      \bottomrule
    \end{tabular}%
  }
\end{table}
%%%%%%%%%%

\subsubsection{Comparison with a Fixed Two-Step Restoration}
To assess the benefit of adaptive tool selection, we compare STEM-AIR with a scenario-specific fixed two-step strategy derived from validation-set exploration (details on how this two-step strategy was obtained are provided in the supplementary). As shown in~\cref{tab:fixed_two_step}, both strategies achieve comparable restoration quality on the test set. However, STEM-AIR requires 4,237 tool calls, 22.1\% fewer than the 5,440 calls required by the fixed strategy. These results demonstrate that adaptive tool selection enables the agent to identify more favorable restoration paths and achieve comparable restoration quality with fewer tool executions.
%%%%%%%%%%
\begin{table}[t]
  \caption{Comparison between the Fixed Two-Step strategy and STEM-AIR across four scenes. Fixed Two-Step uses a constant budget of 1,360 calls per scene; percentages denote the relative reduction in calls achieved by STEM-AIR.}
  \label{tab:fixed_two_step}
  \small
  \setlength{\tabcolsep}{3pt}
  \renewcommand{\arraystretch}{1.1}
  \centering
  \begin{tabular}{l cc ccc}
    \toprule
    \multirow{2}{*}{Scene} & \multicolumn{2}{c}{Fixed Two-Step} & \multicolumn{3}{c}{STEM-AIR} \\
    \cmidrule(lr){2-3} \cmidrule(lr){4-6}
     & PSNR $\uparrow$ & SSIM $\uparrow$ & PSNR $\uparrow$ & SSIM $\uparrow$ & Calls $\downarrow$ \\
    \midrule
    A & 41.84          & \textbf{0.9865} & \textbf{43.71} & 0.9824 & 917   {\footnotesize\color{gray}($-$32.6\%)} \\
    B & \textbf{38.88} & \textbf{0.9718} & 38.60          & 0.9550 & 1,237 {\footnotesize\color{gray}($-$9.0\%)}  \\
    C & \textbf{37.58} & \textbf{0.9770} & 36.45          & 0.9739 & 1,118 {\footnotesize\color{gray}($-$17.8\%)} \\
    D & \textbf{44.24} & \textbf{0.9905} & 42.83          & 0.9811 & 965   {\footnotesize\color{gray}($-$29.0\%)} \\
    \bottomrule
  \end{tabular}
\end{table}
%%%%%%%%%%

%\subsubsection{Robustness across LLM Backbones}
%%%%%%%%%%
%%%%%%%%%%
%To validate the sensitivity of STEM-AIR to the choice of decision model, we replace the LLM backbones in the framework and use different LLMs/VLMs to perform the same decision-making tasks. We evaluate their impact on restoration quality and tool-calling efficiency. As shown in~\cref{tab:llm_backbone}, both LLM backbones achieve comparable restoration performance across all four scene, with similar numbers of tool calls. Overall, the differences in restoration quality across LLM backbones are relatively small, indicating that STEM-AIR exhibits good robustness across the tested decision models and has limited dependence on a specific LLM backbone.
%%%%%%%%%%
\begin{table}[t]
	\centering
	\caption{Template identification accuracy (\%) on STEM2Mat~\cite{yang2026automat}.
		Overall accuracy is the number of correct template identifications divided
		by the total number of images across all tiers (2,736).
		The best value in each column is shown in \textbf{bold}.}
	\label{tab:automat_template_acc}
	\fontsize{7}{9}\selectfont
	\setlength{\tabcolsep}{1pt}
	\begin{tabular*}{\columnwidth}{@{\extracolsep{\fill}}lcccc@{\hspace{0.6em}}cccc@{}}
		\toprule
		\multirow{2}{*}{Method}
		& \multicolumn{4}{c}{Top-1 Acc. (\%) $\uparrow$}
		& \multicolumn{4}{c}{Top-3 + Filter Acc. (\%) $\uparrow$} \\
		\cmidrule(lr){2-5} \cmidrule(lr){6-9}
		& Tier 1 & Tier 2 & Tier 3 & Overall
		& Tier 1 & Tier 2 & Tier 3 & Overall \\
		\midrule
		Raw Input
		& 80.00 & 75.28 & 48.73 & 73.87
		& 82.86 & 75.44 & 48.73 & 74.09 \\
		\midrule
		AutoMat~\cite{yang2026automat}
		& 88.57 & 92.03 & 93.04 & 92.00
		& 91.43 & 92.19 & 93.04 & 92.21 \\
		STEM-AIR (Ours)
		& \textbf{94.29} & \textbf{94.34} & \textbf{96.84} & \textbf{94.48}
		& \textbf{97.14} & \textbf{94.50} & \textbf{96.84} & \textbf{94.70} \\
		\bottomrule
	\end{tabular*}
\end{table}
%%%%%%%%%%
\subsection{Extra Evaluation on Other Tasks}
To assess the impact of image restoration on downstream
material identification, we conduct template retrieval
experiments on the STEM2Mat dataset provided by
AutoMat~\cite{yang2026automat}. We compare the original images with those restored by MoE-DIVAESR, the denoising method used in AutoMat, and STEM-AIR, using the same retrieval pipeline. Candidate templates are ranked based on radial distribution descriptors and L2 distance, followed by elemental filtering of the top three candidates. Results are reported in~\cref{tab:automat_template_acc}. STEM-AIR improves the overall accuracy of the Top-1 and Top-3 + filters in all three tiers, demonstrating that enhanced STEM image quality benefits downstream material template retrieval.

\begin{figure}[t]
	\centering
	\includegraphics[width=\columnwidth]{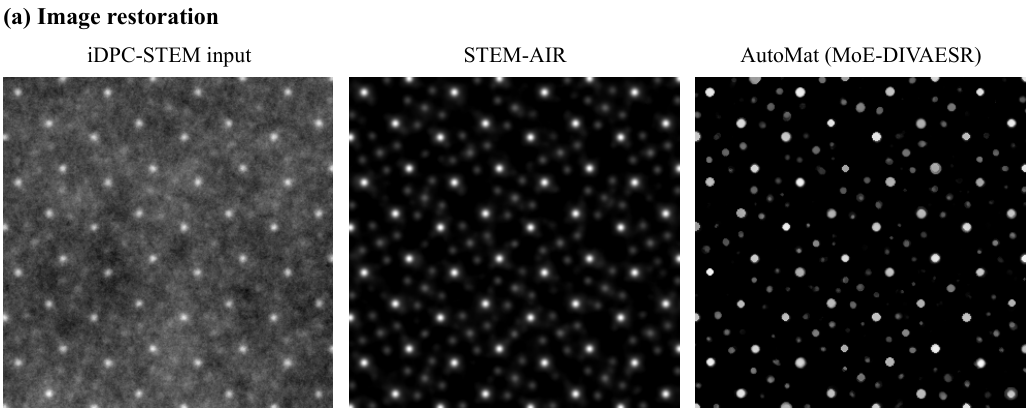}\par
	\includegraphics[width=\columnwidth]{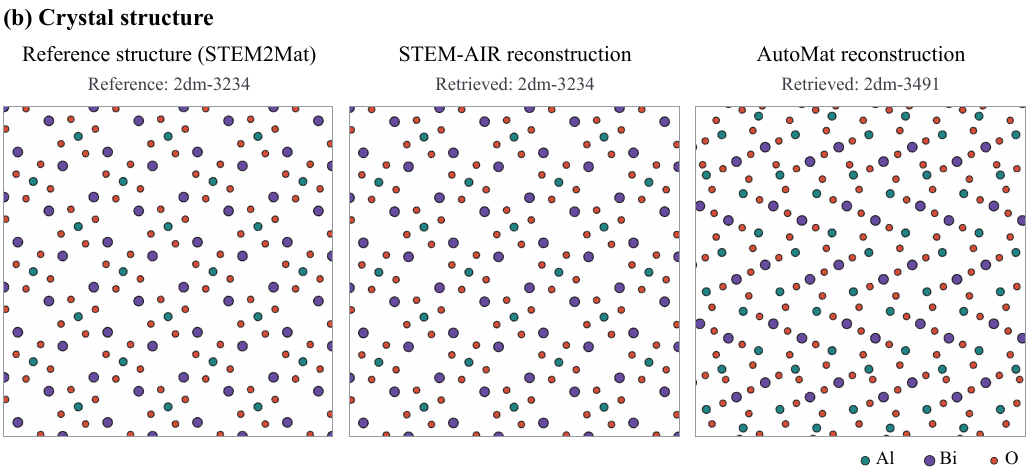}
	\caption{Qualitative comparison of image restoration and downstream
		crystal structure reconstruction on STEM2Mat~\cite{yang2026automat}.
		(a) The same low-dose iDPC-STEM crop is shown before restoration and
		after processing by STEM-AIR or AutoMat~\cite{yang2026automat}.
		(b) With the same retrieval and reconstruction pipeline, the STEM-AIR
		output retrieves the reference material, 2dm-3234, and yields a unit
		cell with the reference composition,
		$\mathrm{Al}_{2}\mathrm{Bi}_{4}\mathrm{O}_{8}$.
		The AutoMat output retrieves 2dm-3491 and yields
		$\mathrm{Al}_{12}\mathrm{Bi}_{12}\mathrm{O}_{34}$.}
	\label{fig:supp_restoration_structure}
\end{figure}

\Cref{fig:supp_restoration_structure} uses STEM2Mat Tier 3 sample as a qualitative example to illustrate how image restoration quality affects downstream template retrieval and crystal structure reconstruction. We feed the restored outputs of AutoMat~\cite{yang2026automat} and STEM-AIR (Ours) on the same low-dose iDPC-STEM image into the identical template-retrieval and CIF reconstruction pipeline used in the main paper.

In~\cref{fig:supp_restoration_structure}(a), both methods markedly improve the visibility of periodic atomic columns, yet show clear differences in signal fidelity: AutoMat~\cite{yang2026automat} renders several bright spots as sharp-edged patches with flattened internal intensities while attenuating the weaker signals between them, whereas STEM-AIR preserves smoother intensity transitions and preserves the faint atomic-column signals between brighter columns. As shown in~\cref{fig:supp_restoration_structure}(b), this difference propagates directly to the downstream stage. Specifically, the AutoMat branch selects 2dm-3491 and produces a reconstructed unit cell of $\mathrm{Al}_{12}\mathrm{Bi}_{12}\mathrm{O}_{34}$, which differs from the reference structure in both stoichiometry and projected atomic arrangement. In contrast, the STEM-AIR branch selects the correct material, 2dm-3234, and produces a reconstructed unit cell of $\mathrm{Al}_{2}\mathrm{Bi}_{4}\mathrm{O}_{8}$ that matches the element counts of the reference cell. After in-plane alignment, the projected atomic arrangement from STEM-AIR also closely agrees with the reference structure.

\section{Conclusion}
In this paper, we propose STEM-AIR, a material-informed agentic framework for unified STEM image restoration. To support restoration under diverse imaging conditions, we constructed a paired STEM dataset covering seven degradation types and four representative scenarios to alleviate the shortage of mixed-degradation data in this field and trained scenario-specific restoration tools accordingly. STEM-AIR combines STEM-adapted degradation perception, no-reference quality feedback, and prior tool skills with rolling planning and reflection-based rollback to adaptively coordinate specialized restoration tools. Experiments across four synthetic degradation scenes demonstrate improved restoration quality over representative baselines. Compared with a fixed two-step strategy derived from validation-set exploration, STEM-AIR achieves comparable restoration quality with 22.1\% fewer tool calls. In addition, restored images improve Top-1 matching accuracy by  2.48\% in downstream template retrieval compared with an existing STEM-to-structure pipeline. These results demonstrate the potential of adaptive tool coordination for STEM image restoration and subsequent structural analysis.

\appendices

\section{Additional Dataset Construction Details}
% Training settings, hyperparameters, etc.

\subsection{Clean Reference Image Generation}
\label{sec:supp_clean_reference}
\noindent\textbf{Simulation settings.}
We obtained 1,695 crystal structures for simulation by screening and preprocessing 7,454 candidate structures from JARVIS-DFT~\cite{choudhary2020joint} and 2DMatPedia~\cite{zhou20192dmatpedia}. For each preprocessed CIF, we simulate STEM imaging along $[001]$ using abTEM~\cite{madsen2020abtem}. We construct the specimen potential on a $2048 \times 2048$ lateral grid using the Kirkland parametrization, the infinite-projection approximation, and a slice thickness of $1\,\text{\AA}$. The probe settings are a $300\,\mathrm{kV}$ accelerating voltage, a $21.3\,\mathrm{mrad}$ convergence semi-angle, a $0.1\,\mathrm{mrad}$ aperture roll-off, and zero defocus. The annular detector has four equal azimuthal sectors, inner and outer collection angles of $4$ and $22\,\mathrm{mrad}$, and an azimuthal rotation of $-\pi/4$. We set the nominal raster step to $0.9$ times the probe's Nyquist sampling interval.

\noindent\textbf{Detector signals and iDPC reconstruction.}
At each scan position $\mathbf{r}$, we sum the diffraction intensity within each detector sector:
\begin{equation}
	S_j^{\mathrm{scan}}(\mathbf{r})
	= \sum_{\mathbf{q}\in\Omega_j}
	\bigl|\Psi_{\mathbf{r}}(\mathbf{q})\bigr|^2,
	\qquad j\in\{0,1,2,3\},
\end{equation}
where $\Psi_{\mathbf{r}}$ is the Fourier transform of the exit wave and $\Omega_j$ contains the reciprocal-space pixels in sector $j$. We Fourier-interpolate each sector image to a target pixel spacing of $0.1\,\text{\AA}/\text{pixel}$ and denote the resulting signals by $S_j$. For the clean reference, we use these signals directly, with Poisson sampling disabled. Indexing the sectors in abTEM's output order, we form the two DPC components from opposite-sector differences:
\begin{equation}
	G_0=S_0-S_2,\qquad G_1=S_3-S_1.
\end{equation}
Here, $G_0$ and $G_1$ correspond to the first and second array axes, respectively. We integrate the DPC field in the Fourier domain~\cite{lazic2016phase}. For each nonzero frequency
$\mathbf{k}=(k_0,k_1)$, we compute
\begin{equation}
	\widehat{U}(\mathbf{k}) =
	\frac{k_0\widehat{G}_0(\mathbf{k})+
		k_1\widehat{G}_1(\mathbf{k})}
	{2\pi\mathrm{i}(k_0^2+k_1^2)}.
\end{equation}
Hats denote two-dimensional discrete Fourier transforms, and $k_0$ and $k_1$ are in cycles per pixel. We set $\widehat{U}(\mathbf{0})=0$ and take the real part of the inverse transform to obtain the reconstructed image $U$.

\noindent\textbf{Intensity scaling and export.}
We apply per-image min--max scaling and quantize the result to 16-bit unsigned integers. At each output pixel $\mathbf{x}$, the stored intensity is
\begin{equation}
	I_{\mathrm{clean}}(\mathbf{x})
	= \left\lfloor
	(2^{16}-1)\frac{U(\mathbf{x})-U_{\min}}{U_{\max}-U_{\min}}
	\right\rfloor,
\end{equation}
where $U_{\min}$ and $U_{\max}$ are the minimum and maximum of $U$. We save one clean reference per CIF as a 16-bit TIFF and convert it to 16-bit PNG for dataset construction. The finite-dose variants use the same reconstruction, with Poisson sampling applied to the four resampled detector signals before taking their differences.

\subsection{Degradation Modeling}
\label{sec:degradation_modeling}

We synthesize seven degradations for degradation perception and iDPC-STEM restoration. For a combination containing Poisson noise ($P$), we follow the AutoMat~\cite{yang2026automat} approach for synthesizing datasets and start from the finite-dose abTEM image of the same CIF on the same sampling grid as its clean reference. All other combinations start from the clean reference. We apply the selected image-domain operators in the following order $D \to F \to R \to J \to Z \to Bp$, then clip and round the result to 16-bit unsigned integers. The image-domain models are adapted from Lobato et al.~\cite{lobato2024deep}. The operator definitions below use the parameters in~\cref{tab:perception_anchors,tab:test_nominal_params}.

\noindent\textbf{Poisson noise ($P$).}
Let $S_j(\mathbf{x})$, $j\in\{0,1,2,3\}$, be the interpolated detector channels from Sec.~\ref{sec:supp_clean_reference}. At electron dose $d$, we sample each channel independently at each pixel,
\begin{equation}
	N_j(\mathbf{x}) \sim \operatorname{Poisson}
	\!\left(d A_{\mathrm{px}}\max\{S_j(\mathbf{x}),10^{-12}\}\right),
\end{equation}
where $A_{\mathrm{px}}=\Delta x\,\Delta y$ is the calibrated pixel area. We reconstruct iDPC images from the count maps $N_j$ using the quadrant differences, Fourier integration, and intensity scaling in Sec.~\ref{sec:supp_clean_reference}. We use six doses, $d\in\{1,2,3,4,5,6\}\times10^4\,\mathrm{e}^{-}/\text{\AA}^2$.

\begin{table}[t]
  \centering
  \caption{Severity settings for data synthesis. For image-domain operators, the medium, high, and very high values are the interpolation anchors for restoration training and validation. Doses are in units of $10^4\,\mathrm{e}^{-}/\text{\AA}^2$.}
  \label{tab:perception_anchors}
  \fontsize{8}{10}\selectfont
  \setlength{\tabcolsep}{2.25pt}
  \renewcommand{\arraystretch}{1.12}
  \begin{tabular*}{\columnwidth}{@{\extracolsep{\fill}}lcccc@{}}
    \toprule
    Parameter & Low & Medium & High & Very high \\
    \midrule
    $P$: d & --- & 5 or 6 & 3 or 4 & 1 or 2 \\
    $D$: $10^2a$               & 30.0   & 10.0   & 5.0   & 2.5 \\
    $F$: $\alpha$          & 0.10   & 0.40   & 0.80   & 1.60 \\
    $R$: $\rho_R$   & 0.001  & 0.010  & 0.015  & 0.020 \\
    $R$: $[m_{\min},m_{\max}]$    & $[0.97,1.03]$ & $[0.75,1.25]$ & $[0.65,1.35]$ & $[0.60,1.40]$ \\
    $R$: $\Delta_m$ & 0.01 & 0.10 & 0.15 & 0.20 \\
    $R$: $[\lambda_{\min},\lambda_{\max}]$ & $[0.01,0.03]$ & $[0.15,0.35]$ & $[0.20,0.45]$ & $[0.25,0.60]$ \\
    $J$: $\sigma_{t,m}$ (X/Y)     & 0.10 & 0.25 & 0.40 & 0.60 \\
    $J$: $\sigma_{t,m}$ (XY)     & 0.10 & 0.25 & 0.40 & 0.60 \\
    $J$: $\phi_t$                & 0.4  & 0.5  & 0.6  & 0.7 \\
    $J$: mode weights            & \multicolumn{4}{c@{}}{$0.7:0.7:0.5$} \\
    $J$: $c_t$                   & \multicolumn{4}{c@{}}{$1$} \\
    $Z$: $\rho_Z$ & 0.00002 & 0.0002 & 0.001 & 0.005 \\
    $Z$: $g_Z$   & 12.00 & 12.00 & 12.40 & 13.11 \\
    $B_p$: $\rho_B$ & 0.00005 & 0.0010 & 0.0025 & 0.0050 \\
    \bottomrule
  \end{tabular*}
\end{table}
\begin{table}[t]
  \centering
  \caption{Degradation types covered in each scenario.}
  \label{tab:scene_compositions}
  \fontsize{8}{10}\selectfont
  \setlength{\tabcolsep}{3pt}
  \renewcommand{\arraystretch}{1.12}
  \begin{tabular}{@{}p{.45\columnwidth}p{\dimexpr.55\columnwidth-2\tabcolsep\relax}@{}}
    \toprule
    Scene & Degradation types \\
    \midrule
    A: Low dose & $P, D$ \\
    B: Fast scan & $F, R, P, D$ \\
    C: Scan instability & $J, P, D$ \\
    D: Detector anomalies & $Z, Bp, P, D$ \\
    \bottomrule
  \end{tabular}
\end{table}

\noindent\textbf{Gaussian detector noise ($D$).}
Let $X$ denote the input to an image-domain operator, with height $H$ and width $W$, and let $Y$ denote its output. We add independent Gaussian noise to each pixel of the input image.
\begin{equation}
	\begin{aligned}
		Y(\mathbf{x}) &= X(\mathbf{x})+\frac{\sigma_0}{a}\epsilon(\mathbf{x}),
		\qquad \epsilon(\mathbf{x})\sim\mathcal N(0,1),\\
		\sigma_0 &= m_c\eta G\sqrt{
			\frac{1-\eta+1/(\delta-1)}{m_c\eta}
			+\frac{\delta_c^2}{m_c^2}}.
	\end{aligned}
\end{equation}
We fix $(G,\eta,m_c,\delta,\delta_c^2)=(10,0.5,100,2,10)$, which gives $\sigma_0\approx88.03$. Smaller $a$ increases the noise standard deviation on the 16-bit intensity scale.

\noindent\textbf{Fast-scan noise ($F$).}
We convolve each row with the detector and readout point spread functions in sequence.
\begin{equation}
	\begin{aligned}
		Y &= X*_x\bar h_{\mathrm{det}}*_x\bar h_{\mathrm{read}},\\
		h_{\mathrm{det}}(t) &=
		\frac{\alpha\mathbf{1}_{t\le0}}{4\pi^2t^2+\alpha^2},\\
		h_{\mathrm{read}}(t) &\propto
		\mathbf{1}_{t\le0}\exp(-t/\beta)
		\sin(2\pi t/\gamma+\theta).
	\end{aligned}
\end{equation}
We sample both kernels on a centered, odd-length integer grid of at most 129 pixels, normalize each by its discrete sum to obtain $\bar h$, and use reflection at the image boundaries. We set $\beta=-3.5\alpha$, $\gamma=1$, and $\theta=\pi/4$. With $\gamma=1$, the sine term is constant on the integer grid, so the normalized readout kernel has a one-sided exponential tail.

%%%%%%%%%%
%input
%%%%%%%%%%
\begin{table}[t]
  \centering
  \caption{Nominal test-set synthesis parameters. Doses are in units of $10^4\,\mathrm{e}^{-}/\text{\AA}^2$, and $\sigma_{t,m}$ is in pixels. The scale $a$ is interpolated from the upper to the lower endpoint.}
  \label{tab:test_nominal_params}
  \fontsize{8}{10}\selectfont
  \setlength{\tabcolsep}{2.25pt}
  \renewcommand{\arraystretch}{1.12}
  \begin{tabular*}{\columnwidth}{@{\extracolsep{\fill}}lccc@{}}
    \toprule
    Parameter & Medium & High & Very high \\
    \midrule
    $P$: $d$ & \multicolumn{3}{c@{}}{$1,2,3,4,5,6$ (discrete)} \\
    $D$: $10^2a$ & $[1.437,1.745]$ & $[1.128,1.437]$ & $[0.820,1.128]$ \\
    $F$: $\alpha$ & $[1.6,2.4]$ & $[2.4,3.2]$ & $[3.2,4.0]$ \\
    $R$: $\rho_R$ & $[0.15,0.25]$ & $[0.25,0.40]$ & $[0.40,0.60]$ \\
    $R$: $[m_{\min},m_{\max}]$ & \multicolumn{3}{c@{}}{$[0.50,1.50]$} \\
    $R$: $\Delta_m$ & \multicolumn{3}{c@{}}{$0.40$} \\
    $R$: $[\lambda_{\min},\lambda_{\max}]$ & $[0.50,0.85]$ & $[0.60,0.95]$ & $[0.70,1.00]$ \\
    $J$: $\sigma_{t,m}$ (X/Y) & $[0.45,0.85]$ & $[0.85,1.40]$ & $[1.40,2.40]$ \\
    $J$: $\sigma_{t,m}$ (XY) & $[0.45,0.65]$ & $[0.65,0.85]$ & $[0.85,1.40]$ \\
    $J$: $\phi_t$ & \multicolumn{3}{c@{}}{$0.7$} \\
    $J$: mode weights & \multicolumn{3}{c@{}}{$0.25:0.25:0.50$} \\
    $J$: $c_t$ & \multicolumn{3}{c@{}}{$(1-\phi_t^{2})^{-1/2}$} \\
    $Z$: $\rho_Z$ & $[0.046,0.069]$ & $[0.069,0.1035]$ & $[0.1035,0.138]$ \\
    $Z$: $g_Z$ & $[13.2,19.8]$ & $[19.8,28.6]$ & $[28.6,38.5]$ \\
    $Bp$: $\rho_B$ & $[0.09,0.16]$ & $[0.16,0.27]$ & $[0.27,0.39]$ \\
    \bottomrule
  \end{tabular*}
\end{table}

\noindent\textbf{Row-line noise ($R$).}
We sample $\operatorname{round}(\rho_R H)$ distinct rows uniformly, selecting at least one row when $\rho_R>0$. Let $\lambda_{\min}$ and $\lambda_{\max}$ denote the lower and upper
bounds on the segment length as a fraction of the image width $W$.
For each selected row, we draw the segment length $|L|$ uniformly from
$\{n_{\min},\ldots,n_{\max}\}$, where
$n_i=\max\{1,\operatorname{round}(\lambda_i W)\}$ for
$i\in\{\min,\max\}$. We then draw a valid start column uniformly. Let \(L\) denote a sampled intra-row line segment, and let \(|L|\) be the number of pixels in \(L\). 

Let \(m_{\min}\) and \(m_{\max}\) be the lower and upper bounds of the intensity scaling factor, respectively, and let \(\Delta_m\) denote the minimum absolute deviation of the scaling factor from \(1\). For each segment, we select either the dark-segment scaling interval \([m_{\min}, 1-\Delta_m]\) or the bright-segment scaling interval \([1+\Delta_m, m_{\max}]\) with equal probability, and then uniformly sample the scaling factor \(m_L\) from the chosen interval.All pixels within the segment are set to the mean input intensity of the segment multiplied by \(m_L\):
\begin{equation}
	\begin{aligned}
		Y(\mathbf{x})=\frac{m_L}{|L|}\sum_{\mathbf{u}\in L} X(\mathbf{u}),
		\qquad \mathbf{x}\in L.
	\end{aligned}
\end{equation}

\noindent\textbf{Scanning jitter distortion ($J$).}
We generate autoregressive displacement sequences along the selected axes $t\in\{x,y\}$, then resample by bicubic interpolation.
\begin{equation}
	\begin{aligned}
		u_{t,k} &= \phi_t u_{t,k-1}+\epsilon_{t,k},\qquad
		\epsilon_{t,k}\sim\mathcal N(0,\sigma_{t,m}^{2}),\\
		Y(x,y) &= \mathcal I_{\mathrm{cubic}}[X]
		\bigl(x+u_{x,x},y+u_{y,y}\bigr).
	\end{aligned}
\end{equation}
For each image assigned scanning jitter, we draw one mode
$m\in\{\mathrm{X},\mathrm{Y},\mathrm{XY}\}$ using the listed weights in
that order. The value of $\sigma_{t,m}$ in~\cref{tab:perception_anchors}
is shared by all active axes and modes. In~\cref{tab:test_nominal_params},
the X/Y entry gives the innovation standard deviation for the active
axis in either single-axis mode, and the XY entry gives the value for
each axis in the dual-axis mode. We initialize each active axis with
$u_{t,0}=c_t\epsilon_{t,0}$. Inactive axes have zero displacement, and
samples outside the image are set to zero.

\begin{figure*}[t]
	\centering
	\includegraphics[width=0.85\textwidth]{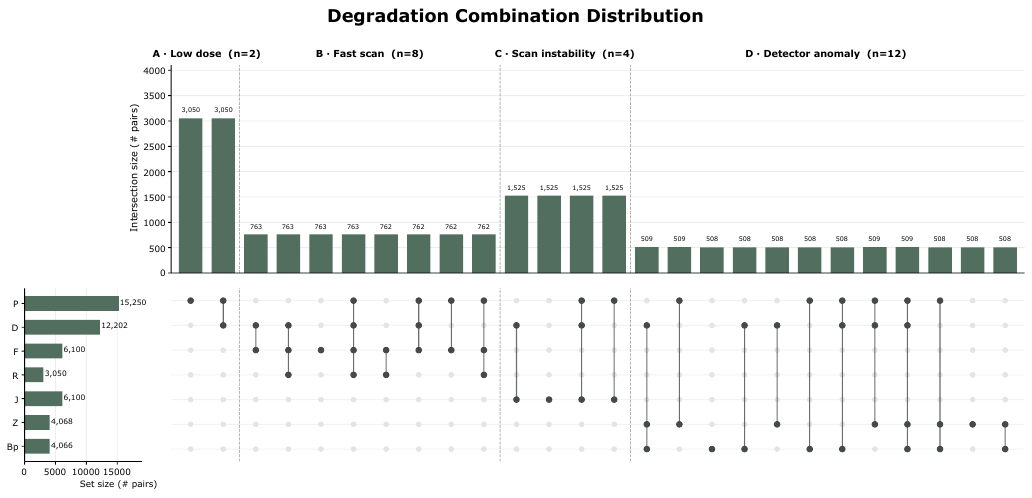}
	\caption{\textbf{Degradation combinations in the restoration training and validation data.} The four scenarios contribute 6,100 degraded–reference pairs each, for a total of 24,400 pairs. Scenarios A–D contain 2, 8, 4, and 12 distinct combinations, respectively. In each column, dark dots identify the degradations present and the vertical bar counts pairs with exactly that combination. Horizontal bars count all pairs containing each degradation.}
	\label{fig:supp_degradation_upset}
\end{figure*}

\noindent\textbf{Zinger noise ($Z$).}
We draw $\operatorname{round}(\rho_Z H W)$ pixels uniformly without replacement. For each selected pixel, we set
\begin{equation}
	\begin{aligned}
		Y(\mathbf{x})=g_Z X(\mathbf{x})
	\end{aligned}
\end{equation}
where $g_Z$ is the multiplicative gain.

\noindent\textbf{Black pixel noise ($Bp$).}
Given a pixel budget $N_B=\operatorname{round}(\rho_B H W)$, we draw square blocks with side lengths uniformly sampled from 1 to 4 pixels and top-left coordinates drawn uniformly from valid positions. We set $Y=X\odot M_B$, where the mask $M_B$ is zero in the placed blocks and one elsewhere. Each block uses its area from the budget, and the process stops when the next sampled block would exceed the remaining budget. Blocks can overlap, so $\rho_B$ controls the total area budget and the number of distinct zeroed pixels may be smaller.

\begin{figure*}[t]
	\centering
	\includegraphics[width=0.8\textwidth]
	{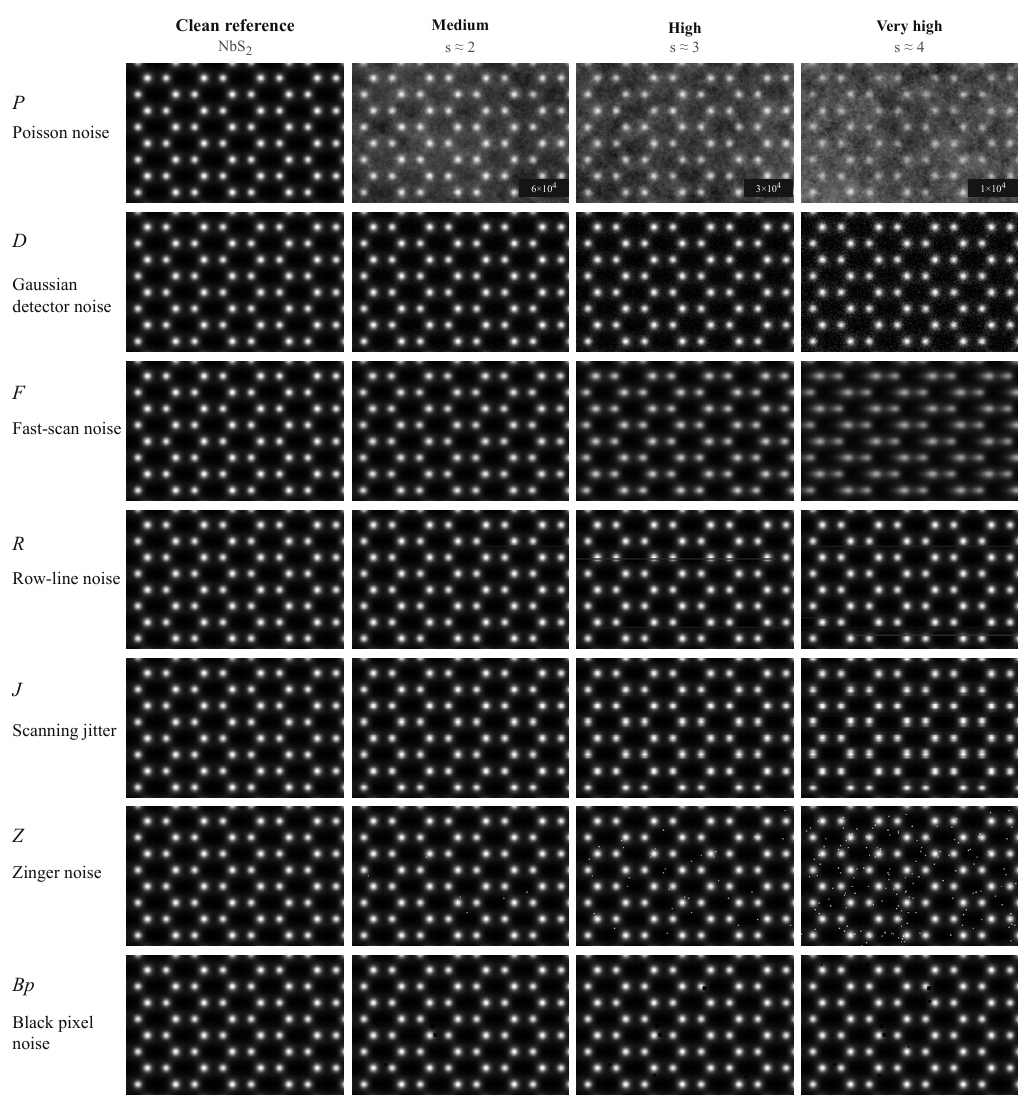}
	\caption{Examples of the seven degradation types in the training set. All panels show the same cropped region from a single clean $\mathrm{NbS}_2$ iDPC-STEM reference image under a shared 16-bit grayscale display range. Except for Poisson noise, the six image-domain degradations are applied independently to the clean reference, whereas Poisson noise is simulated with abTEM at electron doses of $6\times10^4$, $3\times10^4$, and $1\times10^4\,\mathrm{e}^{-}/\mathrm{\AA}^2$.}
	\label{fig:supp_training_example}
\end{figure*}

\subsubsection{Parameter Settings and Sampling}

We define four discrete severity levels (\emph{low}, \emph{medium}, \emph{high}, and \emph{very high}), with parameter values listed in~\cref{tab:perception_anchors}. \Cref{tab:scene_compositions} lists the degradation types covered by each scenario across Scenario~A--D. When synthesizing mixed-degradation samples for DepictQA, we designate one active operator as \emph{primary} and draw its parameters from its full set of available severity levels, while treating the remaining active operators as \emph{accompanying} degradations restricted to \emph{low} or \emph{medium} settings.

\noindent\textbf{Degradation perception.}
To fine-tune DepictQA~\cite{2025depictqa} for STEM degradation assessment, we partition each dataset split into $50\%$ single-degradation samples, $40\%$ mixed-degradation samples, and $10\%$ clean references. Single-degradation samples directly adopt the discrete parameter levels in~\cref{tab:perception_anchors}, whereas each reference in the $40\%$ mixed subset yields one degraded variant per scenario according to the operator combinations in~\cref{tab:scene_compositions}. For any queried degradation type, DepictQA is supervised to answer \emph{no} when the degradation is absent or at the \emph{low} level, and \emph{yes} from \emph{medium} onward.

Across both single-degradation samples and the primary operators of mixed samples, the \emph{low}, \emph{medium}, \emph{high}, and \emph{very high} levels follow a $1:2:2:1$ sampling ratio. For Poisson noise ($P$), the three electron-dose pairs in~\cref{tab:perception_anchors} are sampled in a $2:2:1$ ratio with uniform draws inside each pair; when $P$ acts as an accompanying operator, its dose is set to $5\times10^4$ or $6\times10^4\,\mathrm{e}^{-}/\text{\AA}^2$. All other accompanying operators are sampled equally between \emph{low} and \emph{medium} settings. Primary operator roles are assigned by scenario: $P$ in pure-$P$ mixtures, an equal split between $P$ and $D$ in $P+D$ mixtures, $F$ in Scenario~B, and $J$ in Scenario~C. In Scenario~D, the sole present anomaly serves as the primary operator, or the role is balanced equally between $Z$ and $Bp$ when both occur.

\noindent\textbf{Restoration training and validation.}
Paired training and validation splits are used to train scenario-specific restoration models and select checkpoints, with each clean reference serving as the ground-truth target for four synthesized variants per scenario. \Cref{fig:supp_degradation_upset} shows how the 24,400 restoration training and validation pairs are distributed across 26 degradation combinations in the four scenarios. To cover continuous degradation intensities from \emph{medium} to \emph{very high}, we parameterize each active image-domain operator by a continuous coordinate $s \in [2,4]$, where $s=2, 3, 4$ correspond to the \emph{medium}, \emph{high}, and \emph{very high} anchors in~\cref{tab:perception_anchors}, and intermediate values are linearly interpolated across severity-dependent parameters of that operator. Within each split, scenario, combination, and active image-domain operator, we partition $[2,4]$ into four equal subintervals, subdivide each subinterval into equal-width bins matching its allocated sample count, draw one coordinate uniformly per bin, and randomly permute the resulting coordinates across images. For samples involving Poisson noise ($P$), the six discrete doses are distributed approximately evenly within each split and scenario. \Cref{fig:supp_training_example} illustrates the seven degradation types across different severity levels.

\noindent\textbf{Restoration testing.}
We evaluate restoration on 2,720 paired test images generated from 170 held-out crystal structures, with 680 images per scenario. The test set uses the same six Poisson doses as the training set and extends the severity ranges of several image-domain degradations beyond those used in training.

\Cref{tab:test_nominal_params} lists these test parameter ranges. For samples containing image-domain degradations, we group the images by scene and degradation combination, shuffle each group with a fixed random seed, and partition it as evenly as possible into three severity tiers: medium, high, and very high. Within each tier, samples are placed at uniformly spaced bin midpoints; all image-domain operators applied to a given image share the same tier and relative position, linearly interpolating between their respective parameter endpoints. For Gaussian detector noise, because a smaller scale parameter \(a\) corresponds to stronger noise, \(a\) is interpolated downward from the upper to the lower endpoint as severity increases. In addition, the test set includes 340 Poisson-only (\(P\)) images that directly retain the discrete electron doses of their finite-dose source images. This stricter evaluation setting prevents strong restoration backbones from saturating on in-distribution data and exposes failure cases that require agentic tool selection and replanning.

\begin{figure}[t]
	\centering
	\includegraphics[width=\columnwidth]{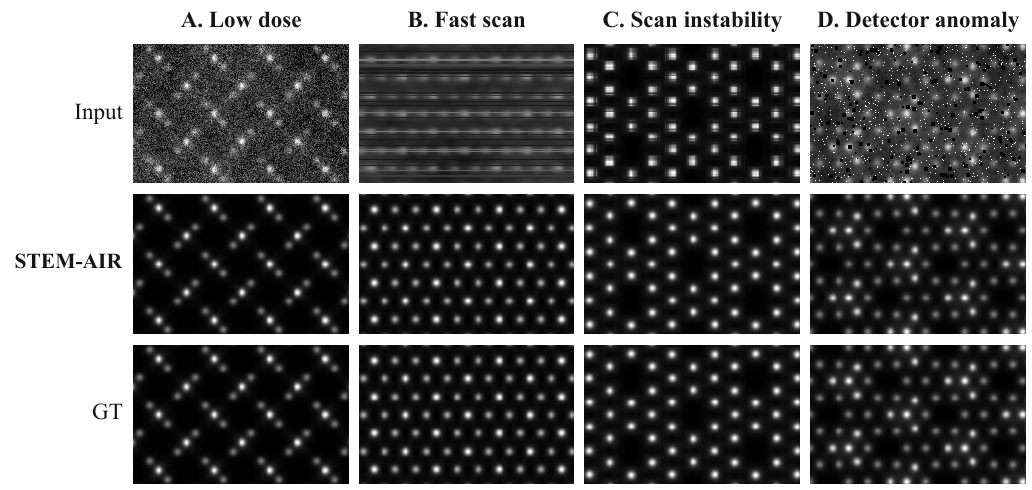}
	\caption{STEM-AIR restoration on one held-out iDPC-STEM image from each scenario. From top to bottom, the rows show the degraded input, the STEM-AIR output, and the clean reference. Input and output PSNRs, measured against the same reference, are 13.48 → 44.98 dB for low dose (A), 15.01 → 45.36 dB for fast scanning (B), 23.32 → 41.88 dB for scan instability (C), and 15.05 → 47.56 dB for detector anomalies (D). Higher PSNR indicates closer pixel-level agreement with the reference.}
	\label{fig:supp_test_restoration}
\end{figure}

\Cref{fig:supp_test_restoration} presents representative test-set inputs and restorations under the~\cref{tab:test_nominal_params} settings. Despite the stronger degradations, STEM-AIR maintains high fidelity on amplitude and localized corruptions. This behavior is consistent with the strong long-range periodicity of atomic lattices in iDPC-STEM images. Intact neighboring unit cells provide redundant structural context that spatial-frequency and non-local restoration networks can exploit to reconstruct corrupted or masked pixels. In contrast, scan-induced blur and geometric jitter directly displace or distort atomic-column positions; under the same settings, these degradations yield lower PSNR both because geometric distortions are harder to invert accurately\cite{braidy2012correcting} and because pixel-wise PSNR heavily penalizes small spatial misalignments.

%%%%%%%%%%
%input
%%%%%%%%%%
\begin{table}[t]
  \centering
  \caption{DepictQA fine-tuning configuration for iDPC-STEM degradation perception.}
  \label{tab:supp_depictqa_training}
  \fontsize{8}{10}\selectfont
  \setlength{\tabcolsep}{3pt}
  \renewcommand{\arraystretch}{1.12}
  \begin{tabular*}{\columnwidth}{@{\extracolsep{\fill}}ll@{}}
    \toprule
    \multicolumn{2}{c}{\textbf{Model and Adaptation}} \\
    \midrule
    Language backbone & Vicuna-7B-v1.5 \\
    Vision encoder & CLIP ViT-L/14 (frozen) \\
    Initialization checkpoint & DQ495K\_Abstractor.pt \\
    LoRA target projections & q\_proj, k\_proj, v\_proj, o\_proj \\
    LoRA rank / alpha / dropout & $16$ / $16$ / $0.1$ \\
    Abstractor layers / heads / queries & $4$ / $8$ / $64$ \\
    \midrule
    \multicolumn{2}{c}{\textbf{Optimization and Training}} \\
    \midrule
    Optimizer & Adam, $(\beta_1,\beta_2)=(0.9,0.95)$ \\
    Peak learning rate & $2\times10^{-4}$ \\
    Weight decay & $10^{-3}$ \\
    Learning-rate schedule & WarmupDecayLR \\
    Warmup / total scheduled steps & $147$ / $1476$ \\
    Gradient clipping & $1.0$ \\
    Micro-batch size per GPU & $1$ \\
    Gradient accumulation steps & $16$ \\
    Effective batch size & $32$ \\
    Precision / distributed training & FP16 / DeepSpeed ZeRO Stage 1 \\
    Training epochs / random seed & $2$ / $131$ \\
    \bottomrule
  \end{tabular*}
\end{table}

\section{Implementation Details}
\subsection{DepictQA Fine-tuning}

\noindent\textbf{Training and validation data.}
We adapt DepictQA~\cite{2025depictqa} to iDPC-STEM images using the degradation-perception dataset. Each question--answer pair asks whether a specified degradation in an image requires restoration (\emph{yes} or \emph{no}). For training, we query every degradation applied to each degraded image and sample two absent degradation types as negative queries. For each clean training image, we query all seven types. The training split contains $23{,}628$ pairs from $6{,}937$ images. For validation, we query all seven degradation types once per image, yielding $6{,}041$ pairs from $863$ images.

\noindent\textbf{Fine-tuning.}
Starting from the pretrained DepictQA~\cite{2025depictqa} checkpoint, we keep the CLIP vision encoder and Vicuna backbone weights frozen while applying LoRA~\cite{hu2021lora} to the query, key, value, and output projections in Vicuna's attention layers. The LoRA adapters, visual abstractor, and visual projection layer are jointly trained with an autoregressive loss computed on the answer tokens, following the model and optimization settings in~\cref{tab:supp_depictqa_training}.

\noindent\textbf{Degradation recognition.}
To evaluate the effectiveness of STEM-specific fine-tuning, we assess the fine-tuned DepictQA~\cite{2025depictqa} on the degradation perception test. Each question requires the model to determine whether a specific degradation requires restoration. As shown in~\cref{tab:supp_depictqa_degradation}, the fine-tuned DepictQA achieves an overall accuracy of 98.21\%, micro-averaged precision of 95.77\%, recall of 92.37\%, and F1-score of 94.04\%. These results demonstrate that STEM-specific fine-tuning enables DepictQA to effectively recognize different degradation types, providing reliable degradation observations for subsequent restoration decisions.

%%%%%%%%%%
%input
%%%%%%%%%%
\begin{table}[t]
  \centering
  \caption{Per-degradation restoration decisions by fine-tuned DepictQA on the synthetic test split.}
  \label{tab:supp_depictqa_degradation}
  \fontsize{8}{10}\selectfont
  \renewcommand{\arraystretch}{1.12}
  \begin{tabular*}{\columnwidth}{@{\extracolsep{\fill}}lccc@{}}
    \toprule
    Degradation       & Precision & Recall & F1 \\
    \midrule
    Poisson noise     & 1.0000 & 1.0000 & 1.0000 \\
    Detector noise    & 0.9068 & 0.7483 & 0.8199 \\
    Fast-scan noise    & 0.8538 & 0.8672 & 0.8605 \\
    Row-line noise & 1.0000 & 0.9886 & 0.9943 \\
    Scanning jitter distortion       & 0.9504 & 0.8984 & 0.9237 \\
    Zinger noise      & 1.0000 & 1.0000 & 1.0000 \\
    Black pixel noise & 0.9800 & 0.9608 & 0.9703 \\
    Overall  & 0.9577 & 0.9237 & 0.9404 \\
    \bottomrule
  \end{tabular*}
\end{table}

\subsection{Agent Implementation Settings}
STEM-AIR is implemented in LangGraph. We use DeepSeek-V4.1-Flash-1017~\cite{xu2026deepseek} as the primary LLM backbone and set the sampling temperature to 0. For the backbone comparison, we replace it with Qwen-3.8-27B-FP8~\cite{qiu2026design} while keeping the prompt structure and tool interface fixed.

A request-interpretation prompt identifies explicitly requested degradation types or marks the request as ambiguous. Planning and reflection share a system prompt that defines the restoration objective, the rules for selecting scene-specific tools, and the criteria for retaining a candidate, rollback, replanning, or stopping. At each step, the controller receives the current degradation and quality observations, the available tools and their skill descriptions, the history of previous attempts, and the JSON schema for its decision.

The planner returns an ordered list of tool calls in JSON. Each entry identifies the tool, its scene, and its target degradations. The executor runs the first entry, passing the retained image path, output directory. The tool returns a structured record containing a success flag and, on success, the candidate image path. The default batch configuration allows up to 12 decision iterations and 8 restoration tool calls per image. Each executed restoration tool consumes one call, including when reflection rolls back its output.

\begin{table*}[t]
	\centering
	\small
	\caption{\textbf{Scenario-specific restoration tools available to STEM-AIR.} Each of five architectures is trained separately for each of the four scenarios, yielding 20 callable tools. The suffix A–D identifies the training scenario. For example, Restormer-A and Restormer-B share an architecture but use weights trained for low-dose and fast-scan restoration, respectively.}
	\label{tab:restoration_tools}
	\begin{tabularx}{\textwidth}{lX lX}
		\toprule
		Scene & Tools & Scene & Tools \\
		\midrule
		\multirow{5}{*}{Scene A}
		& NAFNet-A~\cite{2022nafnet} trained with the NAFNet-GoPro-width32 config
		& \multirow{5}{*}{Scene B}
		& NAFNet-B~\cite{2022nafnet} trained with the NAFNet-GoPro-width32 config \\
		& MambaIR-A~\cite{guo2024mambair} trained with the realDenoising config
		& & MambaIR-B~\cite{guo2024mambair} trained with the realDenoising config \\
		& Restormer-A~\cite{2022restormer} trained with the Denoising config
		& & Restormer-B~\cite{2022restormer} trained with the Denoising config \\
		& SFIN-A~\cite{li2025noise}
		& & SFIN-B~\cite{li2025noise} \\
		& SCGN-A~\cite{li2026statistical}
		& & SCGN-B~\cite{li2026statistical} \\
		\midrule
		\multirow{5}{*}{Scene C}
		& NAFNet-C~\cite{2022nafnet} trained with the NAFNet-GoPro-width32 config
		& \multirow{5}{*}{Scene D}
		& NAFNet-D~\cite{2022nafnet} trained with the NAFNet-GoPro-width32 config \\
		& MambaIR-C~\cite{guo2024mambair} trained with the realDenoising config
		& & MambaIR-D~\cite{guo2024mambair} trained with the realDenoising config \\
		& Restormer-C~\cite{2022restormer} trained with the Denoising config
		& & Restormer-D~\cite{2022restormer} trained with the Denoising config \\
		& SFIN-C~\cite{li2025noise}
		& & SFIN-D~\cite{li2025noise} \\
		& SCGN-C~\cite{li2026statistical}
		& & SCGN-D~\cite{li2026statistical} \\
		\bottomrule
	\end{tabularx}
\end{table*}

\begin{algorithm}[t]
	\caption{Rolling Planning and Reflection}
	\label{alg:rolling_planning}
	\small
	\renewcommand{\algorithmicrequire}{\textbf{Input:}}
	\renewcommand{\algorithmicensure}{\textbf{Output:}}
	\begin{algorithmic}
		\REQUIRE STEM image $I_0$ and user message $m$
		\ENSURE Restored image
		
		\STATE $c \gets \text{\textsc{RootCheckpoint}}(I_0)$
		\STATE $c^\star \gets c$, \quad $H \gets [\,]$
		\STATE $T \gets \text{\textsc{ResolveTargets}}(m,c)$
		\STATE $P \gets \text{\textsc{Plan}}(T,c,H)$
		
		\WHILE{$P \neq \emptyset$ and budget remains}
		\STATE $a \gets \text{\textsc{First}}(P)$, \quad $J \gets a(c.I)$
		\STATE $E \gets
		(\text{\textsc{DepictQA}}(J),\,\text{\textsc{Quality}}(J))$
		\STATE $(d,s) \gets \text{\textsc{Reflect}}(c,J,a,E,H,c^\star)$
		\STATE Append $(c,a,E,d)$ to $H$
		\IF{$d = \mathrm{Keep}$}
		\STATE $c \gets \text{\textsc{ChildCheckpoint}}(c,J,E)$
		\STATE $c^\star \gets c$
		\ENDIF
		\IF{$s \in \{\mathrm{Accept},\mathrm{Stop}\}$ or budget exhausted}
		\STATE \textbf{break}
		\ENDIF
		\STATE $c \gets \text{\textsc{SelectCheckpoint}}(c,H)$
		\IF{$c = \varnothing$}
		\STATE \textbf{break}
		\ENDIF
		\STATE $P \gets \text{\textsc{Replan}}(T,c,H)$
		\ENDWHILE
		\STATE \textbf{return} $c^\star.I$
	\end{algorithmic}
\end{algorithm}
\section{Agent Mechanism Details}

\subsection{Restoration Tool Skill Construction}
Inspired by the offline exploration mechanism of AgenticIR~\cite{agenticir}, we select 169 clean reference images from the validation set of the restoration models and synthesize 2,704 degraded images across four scenarios (A–D) to systematically evaluate single-step restoration and two-step refinement performance.

In the single-step evaluation, the five tools within each scenario independently process the same input, with restoration quality measured by PSNR and SSIM~\cite{wang2004imagepsnr}. Based on overall performance, we partition the tools into initial candidate tiers. Furthermore, for each first-step tool, we evaluate the remaining tools on the same inputs under two settings: (i) samples that remain under-restored after the first tool and (ii) the entire exploration set. These evaluations yield a conditional ranking of alternative tools for under-restored cases and a general ranking of complementary tools, respectively.

In the two-step evaluation, each of the remaining in-scenario tools is applied to the first-step output. By comparing the two-step results against both the first-step output and the result of applying the second-step tool directly to the original input, we quantify the incremental gain of continued processing as well as the practical value of retaining the first-step output. Finally, we consolidate the empirically validated refinement combinations, initial candidate tiers, and substitution rankings into scenario-specific Skill files. Combining current degradation characteristics, no-reference quality feedback, and tool attempt history, the agent retrieves the corresponding Skill content to determine its next action. We show a condensed excerpt of the restoration tool Skill for Scene B.

\begin{Verbatim}[
	fontsize=\small,
	formatcom=\fontfamily{cmtt}\selectfont,
	breaklines=true,
	breaksymbolleft={}
	]
	# Scene B Tool Selection
	## Scene Knowledge
	Primary targets: fast_scan_blur, row_line_artifact. 
	Training context: poisson_noise, detector_noise.
	## Initial candidates
	Tier 1: Restormer_B, MambaIR_B
	Tier 2: NAFNet_B
	Tier 3: SFIN_B, SCGN_B
	Start with Tier 1; lower tiers remain eligible when current evidence supports them.
	## Conditional Alternatives
	After insufficient restoration with Restormer_B:
	Shortfall subgroup: SFIN_B, MambaIR_B, SCGN_B, NAFNet_B
	General complementarity: NAFNet_B, MambaIR_B, SFIN_B, SCGN_B
	...
	
	## Supported continuation
	If the relevant degradation remains after SFIN_B,
	consider applying SCGN_B to the SFIN_B output.
\end{Verbatim}

\subsection{Rolling Planning and Reflection}
As shown in Algorithm.~\ref{alg:rolling_planning}, STEM-AIR formulates a restoration plan based on the user request and initial image assessment, executing only the first tool in the plan at each iteration. After execution, the agent decides whether to retain the candidate image or roll back to the input of the current iteration based on residual degradations, atomic-column periodicity, and no-reference image quality metrics. If further restoration is needed and the tool-call budget remains, the agent selects a checkpoint as described below and replans from its image using feedback from prior tool calls.

\subsection{Rollback Mechanism}
STEM-AIR sets the original image as the initial checkpoint. During a single-step rollback, the system restores the image and its assessment results to their pre-call states while retaining the feedback from that attempt. Each checkpoint permits at most three distinct tool calls, with each tool run once in its fixed configuration. When restoration continues, \textsc{SelectCheckpoint} retains the current checkpoint if fewer than three tools have been tried there and an eligible untried tool remains. Otherwise, it selects the nearest ancestor that meets both conditions. If no such ancestor exists, the search terminates. The reflection module compares each candidate with the best result found so far using residual target degradations, atomic-column periodicity, SNR, and CNR. A keep decision saves the candidate as a child of the checkpoint from which the tool was called and marks it as the new best checkpoint. Both single-step rollback and ancestor backtracking preserve the best checkpoint. At termination, the system returns the image stored at the best checkpoint.

\section{Evaluation Metrics}
\subsection{Atomic Structure Fidelity Metrics}
\label{sec:atomic_metrics}

Atomic-column localization provides a quantitative basis for analyzing atomic-resolution STEM images~\cite{eliasson2024localization}. We therefore evaluate how closely the detected column positions in each restored image agree with those in its clean reference. We evaluate the preservation of atomic column spatial arrangements using three metrics: reference peak detection F1 ($\mathrm{F1}$), localization error ($\mathrm{Loc.}$), and nearest-neighbor spacing error ($\mathrm{NN}$). Reference peaks are extracted from the corresponding clean image for each restored output.

\noindent\textbf{Peak Detection and Matching.}
The same peak detection pipeline is applied to both clean and restored images. Each image is smoothed with a Gaussian kernel ($\sigma = 1\,\text{px}$), and local maxima exceeding $5\%$ of the smoothed maximum intensity are extracted with a minimum Chebyshev distance of $3\,\text{px}$, excluding candidates within $8\,\text{px}$ of the image borders. Sub-pixel coordinates are obtained via three-point parabolic fitting along the horizontal and vertical axes using each peak and its two adjacent pixels, with the offset along each axis clamped to $[-0.5, 0.5]\,\text{px}$.

Let $G = \{g_i\}$ and $P = \{p_j\}$ denote the reference and detected peak sets, respectively. For each restoration method independently, we compute a one-to-one matching over candidate pairs satisfying $\|g_i - p_j\|_2 \le 2\,\text{px}$ via maximum-cardinality minimum-cost bipartite matching---maximizing the number of matched pairs first, and minimizing total Euclidean distance among maximum-cardinality solutions. The resulting matched set is denoted by $M$, where each peak in $G$ and $P$ appears at most once.

\noindent\textbf{Reference Peak Detection F1 ($\mathrm{F1}$, $\uparrow$).}
With $TP = |M|$, $FP = |P| - |M|$, and $FN = |G| - |M|$, the per-image $\mathrm{F1}$ score jointly penalizes missed and spurious peaks:
\begin{equation}
	\mathrm{F1} = \frac{2TP}{2TP + FP + FN}.
\end{equation}

\noindent\textbf{Localization Error ($\mathrm{Loc.}$, $\text{px}$, $\downarrow$).}
Evaluated over each method's matched set $M$, $\mathrm{Loc.}$ measures the mean 2D Euclidean displacement between matched peaks, decoupling positional accuracy from detection completeness:
\begin{equation}
	\mathrm{Loc.} = \frac{1}{|M|} \sum_{(i,j) \in M} \|p_j - g_i\|_2.
\end{equation}

\noindent\textbf{Nearest-Neighbor Spacing Error ($\mathrm{NN}$, $\%$, $\downarrow$).}
On the full reference set $G$, each peak is connected to its nearest neighbor via an undirected edge, retaining each mutual nearest-neighbor pair once. For each method, let $E_M$ denote the subset of reference edges whose endpoints are both matched in $M$. For $\{i,k\} \in E_M$, let $p_{\pi(i)}$ and $p_{\pi(k)}$ be the matched peaks corresponding to $g_i$ and $g_k$, with reference and restored spacings
\begin{equation}
	d_{ik} = \|g_i - g_k\|_2, \qquad \hat{d}_{ik} = \|p_{\pi(i)} - p_{\pi(k)}\|_2.
\end{equation}
The relative spacing error is defined as
\begin{equation}
	\mathrm{NN} = \frac{100}{|E_M|} \sum_{\{i,k\} \in E_M} \frac{|\hat{d}_{ik} - d_{ik}|}{d_{ik}}.
\end{equation}

\noindent\textbf{Aggregation and Edge Cases.}
All three metrics are computed per image and averaged with equal weight within each scene. $\mathrm{F1}$ is averaged over all test images in the scene. $\mathrm{Loc.}$ is undefined when $|M| = 0$, and $\mathrm{NN}$ is undefined when $|E_M| = 0$; scene-level means for these two metrics are computed only over images where the respective metric is defined.

\begin{figure*}[t]
	\centering
	\includegraphics[width=\textwidth]
	{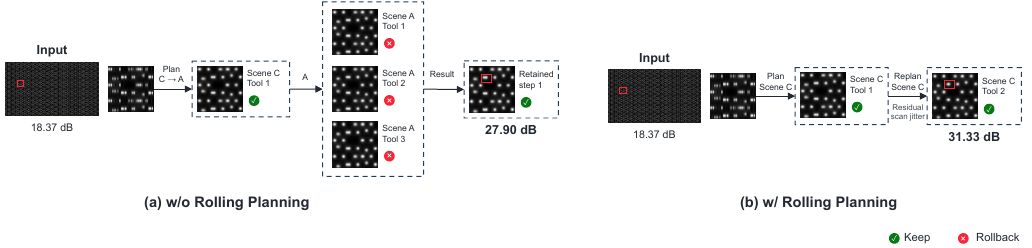}
	\caption{Restoration trajectories with and without rolling planning for the same input (18.37 dB PSNR). (a) Under the initial C → A plan, the agent retains the first scene-C output and rolls back all three scene-A attempts, finishing at 27.90 dB. (b) With rolling planning, the agent detects residual scan jitter after the first scene-C tool and selects a second scene-C tool, reaching 31.33 dB.}
	\label{fig:supp_rolling_planning}
\end{figure*}

\subsection{Downstream Template Retrieval Metrics}
\label{sec:retrieval_metrics}

We evaluate per-image template retrieval accuracy on STEM2Mat~\cite{yang2026automat} using the same template library and retrieval pipeline for both raw and restored images. For each query image, we extract the centroids of atomic-column blobs, compute all pairwise Euclidean distances, and build a normalized distance histogram with a $5\,\text{px}$ bin width as the radial distribution descriptor. Candidate templates are ranked in ascending order of $L_2$ distance to the query descriptor. A retrieval counts as a hit if the selected template's material ID matches the query's reference material ID.

\noindent\textbf{Top-1 Accuracy.}
The rank-1 template is selected directly as the prediction; Top-1 Accuracy is the percentage of query images whose rank-1 template matches the reference material ID.

\noindent\textbf{Top-3 + Filter Accuracy.}
We take the top-3 nearest candidate templates---counted by template, so multiple templates of the same material may appear---and scan them in rank order, selecting the first template whose element set exactly matches the element set in the query metadata. If none of the three candidates satisfies this condition, the selection falls back to the rank-1 template. Only this single selected template is scored against the reference material ID.

\section{Additional Experimental Results}
% Additional ablation experiments.
%%%%%%%%
%input
%%%%%%%%

\begin{table}[t]
  \centering
  \small
  \setlength{\tabcolsep}{3.5pt}
  \caption{Effect of the LLM backbone on STEM-AIR restoration quality and tool use. DeepSeek~\cite{xu2026deepseek} and Qwen~\cite{qiu2026design} use the same prompt structure and restoration-tool interface. Higher PSNR and SSIM indicate better restoration, and Calls counts restoration-tool executions over all 680 test images in each scenario. The PSNR gap is at most 0.46 dB across the four scenarios. Both backbones use 917 calls in A, and Qwen uses fewer calls in B–D.}
  \label{tab:llm_backbone}
  \begin{tabular}{ccccccc}
    \toprule
    \multirow{2}{*}{Scene} & \multicolumn{3}{c}{Ours (DeepSeek)} & \multicolumn{3}{c}{Ours (Qwen)} \\
    \cmidrule(lr){2-4} \cmidrule(lr){5-7}
    & PSNR $\uparrow$ & SSIM $\uparrow$ & Calls $\downarrow$ & PSNR $\uparrow$ & SSIM $\uparrow$ & Calls $\downarrow$ \\
    \midrule
    A & 43.71          & 0.9824          & \textbf{917}   & \textbf{43.94} & \textbf{0.9906} & \textbf{917}   \\
    B & \textbf{38.60} & \textbf{0.9550} & 1,237          & 38.53          & 0.9515          & \textbf{1,204} \\
    C & \textbf{36.45} & \textbf{0.9739} & 1,118          & 36.17          & 0.9696          & \textbf{1,081} \\
    D & \textbf{42.83} & \textbf{0.9811} & 965            & 42.37          & 0.9780          & \textbf{956}   \\
    \bottomrule
  \end{tabular}
\end{table}

\subsection{Robustness across LLM Backbones}
To assess the sensitivity of STEM-AIR to the choice of decision model, we compare different LLM backbones while keeping the prompt structure and tool interface fixed. We use DeepSeek-V4.1-Flash-1017~\cite{xu2026deepseek} and Qwen-3.8-27B-FP8~\cite{qiu2026design} and evaluate their impact on restoration quality and tool-calling efficiency. As shown in~\cref{tab:llm_backbone}, both LLM backbones achieve comparable restoration performance across all four scenarios, with similar numbers of tool calls. Overall, the differences in restoration quality across LLM backbones are relatively small, indicating that STEM-AIR exhibits good robustness across the tested decision models and has limited dependence on a specific LLM backbone.

\subsection{Qualitative Analysis of Rolling Planning}
We provide a qualitative comparison to further illustrate the effect of rolling planning in STEM-AIR. As shown in~\cref{fig:supp_rolling_planning}, without rolling planning, the agent follows the initial restoration sequence without adapting to changes in the degradation state, leaving residual noise. In contrast, STEM-AIR updates its restoration plan based on intermediate feedback, allowing subsequent tool selections to adapt to the current image state.

%%%%%%%%%%
%input
%%%%%%%%%%
\begin{table}[t]
	\centering
	\small
	\setlength{\tabcolsep}{3.5pt}
	\caption{Selection of the fixed two-step baseline on 676 validation images per scenario. We evaluate 20 ordered tool pairs per scenario and select the pair with the highest estimated SSIM among those within 0.05 dB of the best estimated PSNR. At test time, the ground-truth scene label selects the corresponding fixed pair, giving exactly two tool calls per image.}
	\label{tab:supp_fixed_two_step}
	\begin{tabular}{@{}ccccc@{}}
		\toprule
		Scene & First & Second & PSNR (dB) $\uparrow$ & SSIM $\uparrow$ \\
		\midrule
		A & SCGN~\cite{li2026statistical}
		& SFIN~\cite{li2025noise} & 41.71 & 0.9850 \\
		B & NAFNet~\cite{2022nafnet}
		& Restormer~\cite{2022restormer} & 38.84 & 0.9702 \\
		C & Restormer~\cite{2022restormer}
		& SFIN~\cite{li2025noise} & 37.82 & 0.9807 \\
		D & Restormer~\cite{2022restormer}
		& SCGN~\cite{li2026statistical} & 44.32 & 0.9913 \\
		\bottomrule
	\end{tabular}
\end{table}

\subsection{Fixed Two-Step Strategy}
To construct a fixed two-step baseline per scene, we select one ordered tool pair using the $N{=}676$ degraded validation images from the Restoration Tool Skill exploration. All five scene-specific tools first process the full validation set. We retain every first-step output with $\mathrm{PSNR} < 30~\mathrm{dB}$ or $\mathrm{SSIM} < 0.95$, together with a random subsample of outputs that satisfy both quality criteria, and apply each of the remaining four tools to the selected subset to form 20 candidate pairs per scene.

We estimate each pair's full-set mean score $\hat{\mu}$ via inverse-probability weighting:
\begin{equation}
	\hat{\mu} = \bar{m}_1 + \frac{1}{N} \sum_{i \in \mathcal{S}} \frac{\Delta_i}{\pi_i},
\end{equation}
where $\bar{m}_1$ is the first tool's mean metric over all $N$ images, $\mathcal{S}$ is the subset evaluated by the second tool, $\Delta_i$ is the metric change after the second step, and $\pi_i$ is the inclusion probability of sample $i$ ($\pi_i{=}1$ for retained shortfall samples). Within each scene, we select the pair with the highest estimated SSIM among candidates within $0.05~\mathrm{dB}$ of the maximum estimated PSNR (\cref{tab:supp_fixed_two_step}). These four sequences are frozen prior to testing: each test image is processed sequentially by the pair corresponding to its ground-truth scene label, incurring exactly two tool calls per image.

\bibliographystyle{IEEEtran}
\bibliography{references}

@article{brown2020language,
	title={Language models are few-shot learners},
	author={Brown, Tom and Mann, Benjamin and Ryder, Nick and Subbiah, Melanie and Kaplan, Jared D and Dhariwal, Prafulla and Neelakantan, Arvind and Shyam, Pranav and Sastry, Girish and Askell, Amanda and others},
	journal={Advances in neural information processing systems},
	volume={33},
	pages={1877--1901},
	year={2020}
}

@inproceedings{agenticir,
	author = {Zhu, Kaiwen and Gu, Jinjin and You, Zhiyuan and Qiao, Yu and Dong, Chao},
	booktitle = {International Conference on Learning Representations},
	editor = {Y. Yue and A. Garg and N. Peng and F. Sha and R. Yu},
	pages = {57985--58013},
	title = {An Intelligent Agentic System for Complex Image Restoration Problems},
	url = {https://proceedings.iclr.cc/paper_files/paper/2025/file/921ac785fa9edc73cacaf2664f43d234-Paper-Conference.pdf},
	volume = {2025},
	year = {2025}
}

@article{lin2021temimagenet,
	title={TEMImageNet training library and AtomSegNet deep-learning models for high-precision atom segmentation, localization, denoising, and deblurring of atomic-resolution images},
	author={Lin, Ruoqian and Zhang, Rui and Wang, Chunyang and Yang, Xiao-Qing and Xin, Huolin L},
	journal={Scientific reports},
	volume={11},
	number={1},
	pages={5386},
	year={2021},
	publisher={Nature Publishing Group UK, London}
}

@article{yankovich2015high,
	title={High-precision scanning transmission electron microscopy at coarse pixel sampling for reduced electron dose},
	author={Yankovich, Andrew B and Berkels, Benjamin and Dahmen, Wolfgang and Binev, Peter and Voyles, Paul M},
	journal={Advanced Structural and Chemical Imaging},
	volume={1},
	number={1},
	pages={2},
	year={2015},
	publisher={Springer}
}

@article{li2026statistical,
	title={Statistical characteristic-guided denoising for rapid high-resolution transmission electron microscopy imaging},
	author={Li, Hesong and Wu, Ziqi and Shao, Ruiwen and Fu, Ying},
	journal={arXiv preprint arXiv:2603.18834},
	year={2026}
}

@inproceedings{li2025noise,
	title={Noise calibration and spatial-frequency interactive network for stem image enhancement},
	author={Li, Hesong and Wu, Ziqi and Shao, Ruiwen and Zhang, Tao and Fu, Ying},
	booktitle={2025 IEEE/CVF Conference on Computer Vision and Pattern Recognition (CVPR)},
	pages={21287--21296},
	year={2025},
	organization={IEEE}
}

@inproceedings{guo2024mambair,
	title={Mambair: A simple baseline for image restoration with state-space model},
	author={Guo, Hang and Li, Jinmin and Dai, Tao and Ouyang, Zhihao and Ren, Xudong and Xia, Shu-Tao},
	booktitle={European conference on computer vision},
	pages={222--241},
	year={2024},
	organization={Springer}
}

@article{choudhary2020joint,
	title={The joint automated repository for various integrated simulations (JARVIS) for data-driven materials design},
	author={Choudhary, Kamal and Garrity, Kevin F and Reid, Andrew CE and DeCost, Brian and Biacchi, Adam J and Hight Walker, Angela R and Trautt, Zachary and Hattrick-Simpers, Jason and Kusne, A Gilad and Centrone, Andrea and others},
	journal={npj computational materials},
	volume={6},
	number={1},
	pages={173},
	year={2020},
	publisher={Nature Publishing Group UK London}
}

@article{zhou20192dmatpedia,
	title={2DMatPedia, an open computational database of two-dimensional materials from top-down and bottom-up approaches},
	author={Zhou, Jun and Shen, Lei and Costa, Miguel Dias and Persson, Kristin A and Ong, Shyue Ping and Huck, Patrick and Lu, Yunhao and Ma, Xiaoyang and Chen, Yiming and Tang, Hanmei and others},
	journal={Scientific data},
	volume={6},
	number={1},
	pages={86},
	year={2019},
	publisher={Nature Publishing Group UK London}
}

@article{madsen2020abtem,
	title={abTEM: Ab initio transmission electron microscopy image simulation},
	author={Madsen, Jacob and Susi, Toma},
	journal={Microscopy and Microanalysis},
	volume={26},
	number={S2},
	pages={448--450},
	year={2020},
	publisher={Oxford University Press}
}

@inproceedings{yang2026automat,
	title     = {{AutoMat}: Physics-Guided Agentic Reasoning for Solving Ill-Posed Inverse Microscopy Problems},
	author    = {Yang, Yaotian and Tang, Yiwen and Chen, Yizhe and Chen, Xiao
	and Qiu, Jiangjie and Xiong, Hao and Yin, Haoyu and Luo, Zhiyao
	and Zhang, Yifei and Tao, Sijia and Li, Wentao and Zhang, Qinghua
	and Li, Yuqiang and Ouyang, Wanli and Zhao, Bin and Wang, Xiaonan
	and Wei, Fei},
	booktitle = {Proceedings of the 43rd International Conference on Machine Learning},
	series    = {Proceedings of Machine Learning Research},
	volume    = {306},
	publisher = {PMLR},
	year      = {2026}
}

@article{lobato2024deep,
	title={Deep convolutional neural networks to restore single-shot electron microscopy images},
	author={Lobato, Iv{\'a}n and Friedrich, Thomas and Van Aert, Sandra},
	journal={npj Computational Materials},
	volume={10},
	number={1},
	pages={10},
	year={2024},
	publisher={Nature Publishing Group UK London}
}

@article{2025depictqa,
	title={Enhancing descriptive image quality assessment with a large-scale multi-modal dataset},
	author={You, Zhiyuan and Gu, Jinjin and Cai, Xin and Li, Zheyuan and Zhu, Kaiwen and Dong, Chao and Xue, Tianfan},
	journal={IEEE Transactions on Image Processing},
	volume={34},
	pages={8201--8215},
	year={2025},
	publisher={IEEE}
}

@article{wang2020noise2atom,
	title={Noise2Atom: unsupervised denoising for scanning transmission electron microscopy images},
	author={Wang, Feng and Henninen, Trond R and Keller, Debora and Erni, Rolf},
	journal={Applied Microscopy},
	volume={50},
	number={1},
	pages={23},
	year={2020},
	publisher={Springer}
}

@article{ihara2022deep,
	title={Deep learning-based noise filtering toward millisecond order imaging by using scanning transmission electron microscopy},
	author={Ihara, Shiro and Saito, Hikaru and Yoshinaga, Mizumo and Avala, Lavakumar and Murayama, Mitsuhiro},
	journal={Scientific reports},
	volume={12},
	number={1},
	pages={13462},
	year={2022},
	publisher={Nature Publishing Group UK, London}
}

@inproceedings{airnet2022,
	title={All-in-one image restoration for unknown corruption},
	author={Li, Boyun and Liu, Xiao and Hu, Peng and Wu, Zhongqin and Lv, Jiancheng and Peng, Xi},
	booktitle={2022 IEEE/CVF Conference on Computer Vision and Pattern Recognition (CVPR)},
	pages={17431--17441},
	year={2022},
	organization={IEEE}
}

@article{promptir2023,
	title={Promptir: Prompting for all-in-one image restoration},
	author={Potlapalli, Vaishnav and Zamir, Syed Waqas and Khan, Salman H and Shahbaz Khan, Fahad},
	journal={Advances in neural information processing systems},
	volume={36},
	pages={71275--71293},
	year={2023}
}

@inproceedings{2021swinir,
	title={Swinir: Image restoration using swin transformer},
	author={Liang, Jingyun and Cao, Jiezhang and Sun, Guolei and Zhang, Kai and Van Gool, Luc and Timofte, Radu},
	booktitle={2021 IEEE/CVF international conference on computer vision workshops (ICCVW)},
	pages={1833--1844},
	year={2021},
	organization={IEEE}
}

@inproceedings{2022restormer,
	title={Restormer: Efficient transformer for high-resolution image restoration},
	author={Zamir, Syed Waqas and Arora, Aditya and Khan, Salman and Hayat, Munawar and Khan, Fahad Shahbaz and Yang, Ming-Hsuan},
	booktitle={Proceedings of the IEEE/CVF conference on computer vision and pattern recognition},
	pages={5728--5739},
	year={2022}
}

@inproceedings{2022nafnet,
	title={Simple baselines for image restoration},
	author={Chen, Liangyu and Chu, Xiaojie and Zhang, Xiangyu and Sun, Jian},
	booktitle={European conference on computer vision},
	pages={17--33},
	year={2022},
	organization={Springer}
}

@article{multiagent2026,
	title={Multi-agent image restoration},
	author={Jiang, Xu and Li, Gehui and Chen, Bin and Zhang, Jian},
	journal={International Journal of Computer Vision},
	volume={134},
	number={5},
	pages={205},
	year={2026},
	publisher={Springer}
}

@inproceedings{2026hybridagent,
	title={Hybrid agents for image restoration},
	author={Li, Bingchen and Li, Xin and Lu, Yiting and Chen, Zhibo},
	booktitle={Proceedings of the IEEE/CVF Conference on Computer Vision and Pattern Recognition},
	pages={22636--22647},
	year={2026}
}

@article{20254kagent,
	title={4kagent: agentic any image to 4k super-resolution},
	author={Zuo, Yushen and Zheng, Qi and Wu, Mingyang and Jiang, Xinrui and Li, Renjie and Wang, Jian and Zhang, Yide and Mai, Gengchen and Wang, Lihong V and Zou, James and others},
	journal={arXiv preprint arXiv:2507.07105},
	year={2025}
}

@article{2024restoreagent,
	title={Restoreagent: Autonomous image restoration agent via multimodal large language models},
	author={Chen, Haoyu and Li, Wenbo and Gu, Jinjin and Ren, Jingjing and Chen, Sixiang and Ye, Tian and Pei, Renjing and Zhou, Kaiwen and Song, Fenglong and Zhu, Lei},
	journal={Advances in Neural Information Processing Systems},
	volume={37},
	pages={110643--110666},
	year={2024}
}

@article{choudhary2025microscopygpt,
	title={MicroscopyGPT: generating atomic-structure captions from microscopy images of 2D materials with vision-language transformers},
	author={Choudhary, Kamal},
	journal={The Journal of Physical Chemistry Letters},
	volume={16},
	number={27},
	pages={7028},
	year={2025}
}

@article{lee2020deep,
	title={Deep learning enabled strain mapping of single-atom defects in two-dimensional transition metal dichalcogenides with sub-picometer precision},
	author={Lee, Chia-Hao and Khan, Abid and Luo, Di and Santos, Tatiane P and Shi, Chuqiao and Janicek, Blanka E and Kang, Sangmin and Zhu, Wenjuan and Sobh, Nahil A and Schleife, Andr{\'e} and others},
	journal={Nano letters},
	volume={20},
	number={5},
	pages={3369--3377},
	year={2020},
	publisher={ACS Publications}
}

@article{yucelen2018phase,
	title={Phase contrast scanning transmission electron microscopy imaging of light and heavy atoms at the limit of contrast and resolution},
	author={Y{\"u}celen, Emrah and Lazi{\'c}, Ivan and Bosch, Eric GT},
	journal={Scientific reports},
	volume={8},
	number={1},
	pages={2676},
	year={2018},
	publisher={Nature Publishing Group UK, London}
}

@article{de2021imaging,
	title={Imaging atomic motion of light elements in 2D materials with 30 kV electron microscopy},
	author={De Graaf, Sytze and Ahmadi, Majid and Lazi{\'c}, Ivan and Bosch, Eric GT and Kooi, Bart J},
	journal={Nanoscale},
	volume={13},
	number={48},
	pages={20683--20691},
	year={2021},
	publisher={The Royal Society of Chemistry}
}

@article{shen2020atomic,
	title={Atomic spatial and temporal imaging of local structures and light elements inside zeolite frameworks},
	author={Shen, Boyuan and Chen, Xiao and Cai, Dali and Xiong, Hao and Liu, Xin and Meng, Changgong and Han, Yu and Wei, Fei},
	journal={Advanced Materials},
	volume={32},
	number={4},
	pages={1906103},
	year={2020},
	publisher={Wiley Online Library}
}

@article{xu2026deepseek,
	title={Deepseek-v4. 1-flash: Pushing the limits of kv cache compression},
	author={Xu, Anyi and Li, B and Lin, Bangcai and Xue, Bing and Xian, BingCheng and Xu, Bingzheng and Wu, Bochao and Zhang, Bowei and Deng, Boyi and Yu, CC and others},
	journal={arXiv preprint arXiv:2609.19969},
	year={2026}
}

@article{qiu2026design,
	title={On the design of qwen3. 8-next architecture: Evaluation, efficiency, and training stability},
	author={Qiu, Zihan and Wang, Zekun and Li, Xiao and Li, Yanpeng and Xu, Yang and Wang, Yixuan and Zhang, Huaqing and Men, Rui and Mao, Bochao and Zhang, Chengruidong and others},
	journal={arXiv preprint arXiv:2608.30320},
	year={2026}
}

@inproceedings{li2023blip,
	title={Blip-2: Bootstrapping language-image pre-training with frozen image encoders and large language models},
	author={Li, Junnan and Li, Dongxu and Savarese, Silvio and Hoi, Steven},
	booktitle={International conference on machine learning},
	pages={19730--19742},
	year={2023},
	organization={PmLR}
}

@article{liu2023visual,
	title={Visual instruction tuning},
	author={Liu, Haotian and Li, Chunyuan and Wu, Qingyang and Lee, Yong Jae},
	journal={Advances in neural information processing systems},
	volume={36},
	pages={34892--34916},
	year={2023}
}

@article{hu2021lora,
	title={Lora: Low-rank adaptation of large language models},
	author={Hu, Edward J and Shen, Yelong and Wallis, Phillip and Allen-Zhu, Zeyuan and Li, Yuanzhi and Wang, Shean and Wang, Lu and Chen, Weizhu},
	journal={arXiv preprint arXiv:2106.09685},
	year={2021}
}

@article{wang2004imagepsnr,
	title={Image quality assessment: from error visibility to structural similarity},
	author={Wang, Zhou and Bovik, Alan C and Sheikh, Hamid R and Simoncelli, Eero P},
	journal={IEEE transactions on image processing},
	volume={13},
	number={4},
	pages={600--612},
	year={2004},
	publisher={IEEE}
}

@article{tong2026point,
	title={Point defects in monolayer WSi2N4 and MoSi2N4},
	author={Tong, Jinmeng and Cao, Yu and Wang, Yuan-Kun and Liu, Zhibo and Yang, Dayong and He, Chengjian and Xu, Chuan and Liu, Peitao and Li, Shao-Chun and Chen, Xing-Qiu and others},
	journal={Nature Communications},
	volume={17},
	number={1},
	pages={4319},
	year={2026},
	publisher={Nature Publishing Group UK, London}
}

@article{ma2023situ,
	title={In situ imaging of the atomic phase transition dynamics in metal halide perovskites},
	author={Ma, Mengmeng and Zhang, Xuliang and Chen, Xiao and Xiong, Hao and Xu, Liang and Cheng, Tao and Yuan, Jianyu and Wei, Fei and Shen, Boyuan},
	journal={Nature Communications},
	volume={14},
	number={1},
	pages={7142},
	year={2023},
	publisher={Nature Publishing Group UK, London}
}

@article{eliasson2024localization,
	title={Localization and segmentation of atomic columns in supported nanoparticles for fast scanning transmission electron microscopy},
	author={Eliasson, Henrik and Erni, Rolf},
	journal={npj Computational Materials},
	volume={10},
	number={1},
	pages={168},
	year={2024},
	publisher={Nature Publishing Group UK, London}
}

@article{manzorro2022exploring,
	title={Exploring blob detection to determine atomic column positions and intensities in time-resolved TEM images with ultra-low signal-to-noise},
	author={Manzorro, Ramon and Xu, Yuchen and Vincent, Joshua L and Rivera, Roberto and Matteson, David S and Crozier, Peter A},
	journal={Microscopy and Microanalysis},
	volume={28},
	number={6},
	pages={1917--1930},
	year={2022},
	publisher={Oxford University Press}
}

@article{lazic2016phase,
	title={Phase contrast STEM for thin samples: Integrated differential phase contrast},
	author={Lazi{\'c}, Ivan and Bosch, Eric GT and Lazar, Sorin},
	journal={Ultramicroscopy},
	volume={160},
	pages={265--280},
	year={2016},
	publisher={Elsevier}
}

@article{nord2017atomap,
	title={Atomap: a new software tool for the automated analysis of atomic resolution images using two-dimensional Gaussian fitting},
	author={Nord, Magnus and Vullum, Per Erik and MacLaren, Ian and Tybell, Thomas and Holmestad, Randi},
	journal={Advanced structural and chemical imaging},
	volume={3},
	number={1},
	pages={9},
	year={2017},
	publisher={Springer}
}

@article{braidy2012correcting,
	title={Correcting scanning instabilities from images of periodic structures},
	author={Braidy, Nadi and Le Bouar, Yann and Lazar, Sorin and Ricolleau, Christian},
	journal={Ultramicroscopy},
	volume={118},
	pages={67--76},
	year={2012},
	publisher={Elsevier}
}

@article{luo2022high,
	title={High-precision atomic-scale strain mapping of nanoparticles from STEM images},
	author={Luo, Xiaonan and Varambhia, Aakash and Song, Weixin and Ozkaya, Dogan and Lozano-Perez, Sergio and Nellist, Peter D},
	journal={Ultramicroscopy},
	volume={239},
	pages={113561},
	year={2022},
	publisher={Elsevier}
}

@article{leitherer2023automatic,
	title={Automatic identification of crystal structures and interfaces via artificial-intelligence-based electron microscopy},
	author={Leitherer, Andreas and Yeo, Byung Chul and Liebscher, Christian H and Ghiringhelli, Luca M},
	journal={npj Computational Materials},
	volume={9},
	number={1},
	pages={179},
	year={2023},
	publisher={Nature Publishing Group UK, London}
}
\end{document}